\documentclass[10pt,twocolumn,letterpaper]{article}

\PassOptionsToPackage{table}{xcolor}
\usepackage[pagenumbers]{cvpr} % To force page numbers, e.g. for an arXiv version

\usepackage{float}
\usepackage{algorithm}
\usepackage{multirow}
\usepackage[most]{tcolorbox}
\usepackage{tikz}
\usepackage{textcomp} % \texttimes
  \usepackage{makecell}

\usepackage{xcolor}
\usepackage{graphicx}
\usepackage{tikz}
\usetikzlibrary{arrows.meta,positioning,calc}
\usepackage[most]{tcolorbox}
\usepackage{tabularx,booktabs,array}

\definecolor{evoNavy}{HTML}{123A70}
\definecolor{evoBlue}{HTML}{1F67C1}
\definecolor{evoBlueFill}{HTML}{EEF5FF}
\definecolor{evoTeal}{HTML}{157A78}
\definecolor{evoTealFill}{HTML}{ECF8F6}
\definecolor{evoOrange}{HTML}{D97706}
\definecolor{evoOrangeFill}{HTML}{FFF5E6}
\definecolor{evoPurple}{HTML}{6D4BC3}
\definecolor{evoPurpleFill}{HTML}{F3EFFF}
\definecolor{evoInk}{HTML}{172033}
\definecolor{evoMuted}{HTML}{5F6B7A}

\usetikzlibrary{arrows.meta,positioning}

\usepackage{adjustbox}

\usepackage{fontawesome5}
\newcommand{\corremail}{\faIcon[regular]{envelope}}
\usepackage{url}
\usepackage{amssymb}
\usepackage{adjustbox}
\usepackage{amsmath}
\usepackage{pifont}
\usepackage{makecell}
\usepackage{balance}
\usepackage{tcolorbox}
\usepackage{subcaption}
\usepackage{multirow}
\usepackage{booktabs} 
\usepackage{tabularx}
\usepackage{url}
\usepackage{wrapfig}
\usepackage[noend]{algpseudocode}
\usepackage{booktabs}
\newenvironment{icompact}{
	\begin{list}{$\bullet$}{
			\itemindent -.05em
			\parsep 0pt plus 1pt
			\partopsep 0pt plus 1pt
			\topsep 2pt plus 2pt minus 2pt
			\itemsep 0pt plus 1.3pt
			\parskip 0pt plus 2pt
			\leftmargin 0.13in}
	}
	{\normalsize
	\end{list}
}
\newcommand{\para}[1]{\vspace{2pt}\noindent{\textbf{#1}}\hspace{10pt}\vspace{0.1pt}}

\newcommand{\subpara}[1]{\vspace{2pt}\noindent{\textit{#1}}\hspace{10pt}\vspace{0.1pt}}
\definecolor{cvprblue}{rgb}{0.21,0.49,0.74}
\usepackage[breaklinks,colorlinks,allcolors=cvprblue]{hyperref}

\def\confName{CVPR}
\def\confYear{2027}

\usepackage{textcomp}

\title{\texttt{RectifyFlow}: Plan Upfront, Rectify Selectively for Cost-Efficient Edge–Cloud Tool-Using Agents}
\author{Weixiang Han\textsuperscript{1}, Linzhuang Zou\textsuperscript{1}, Yi Liu\textsuperscript{2}, Chenyang Si\textsuperscript{1},\\
Cong Wang\textsuperscript{2}, Caifeng Shan\textsuperscript{1}, Yueming Lyu\textsuperscript{1\corremail}\\
\textsuperscript{1}Nanjing University\\
\textsuperscript{2}City University of Hong Kong
}

\begin{document}

\maketitle
\begingroup
\renewcommand{\thefootnote}{\corremail}
\footnotetext{ Corresponding author.}
\endgroup
\begin{abstract}
Tool-using agents increasingly rely on cloud LLMs to execute complex multi-step workflows, but repeated LLM calls incur substantial monetary cost. Edge-side small models (SMs) offer a cheaper alternative, yet their weaker reasoning can compromise execution quality. Edge–cloud collaboration therefore promises a better quality--cost trade-off, but existing approaches remain inefficient for tool use: iterative execution triggers frequent cloud interactions, while local decision errors can propagate through dependent operations and cause costly replanning. We propose \texttt{RectifyFlow}, a cost-efficient edge--cloud framework that minimizes cloud involvement while containing edge-side execution errors. First, Dual-View Plan Construction produces structured plans that guide the edge SM through multiple dependent operations with limited cloud intervention, avoiding repeated cloud reasoning during execution. Second, when execution deviates from the plan, Dependency-Aware Plan Rectification identifies the deviation source, traces its downstream impact, and selectively repairs only the affected plan components, rather than regenerating the entire plan. Across BFCL and ToolSandbox, \texttt{RectifyFlow} retains 94.6\% and 91.8\% of Cloud-only performance while reducing cloud API cost by approximately 2.5$\times$ and 2.1$\times$, respectively. Against nine representative baselines, \texttt{RectifyFlow} achieves approximately 1.5$\times$ higher task performance at 1.3$\times$ lower cost, demonstrating a substantially improved quality--cost trade-off for tool-using agents. 
% The code will be publicly available at \url{https://github.com/NICE-PRLab}.
\end{abstract}

\section{Introduction}
\label{sec-intro}

Recent advances in large language models (LLMs) have enabled tool-use agents capable of autonomously coordinating multi-step tool operations through execution feedback~\citep{drouin2024workarena, yang2024swe}. Such agents have demonstrated practical potential in emerging applications, including software engineering automation (\eg, OpenAI's Codex) and personal assistance (\eg, Meta's Muse). To ensure high-quality task execution, existing tool-use agent systems typically rely on cloud LLMs. However, these advanced LLMs introduce prohibitive monetary costs. To mitigate this cost, existing studies explore edge--cloud collaboration as a promising paradigm by deploying small models (SMs) on edge devices and dynamically deciding whether each task step should be executed by the SM or cloud LLM based on its complexity. This paradigm leverages SMs for low-cost execution of simple steps and LLMs for complex steps requiring stronger reasoning capability, thereby reducing inference costs while maintaining task quality~\citep{shao2025division, dong2025hybridflow, liu2026aims}.

\begin{figure}[t]
    \centering
    \includegraphics[width=0.95\columnwidth]{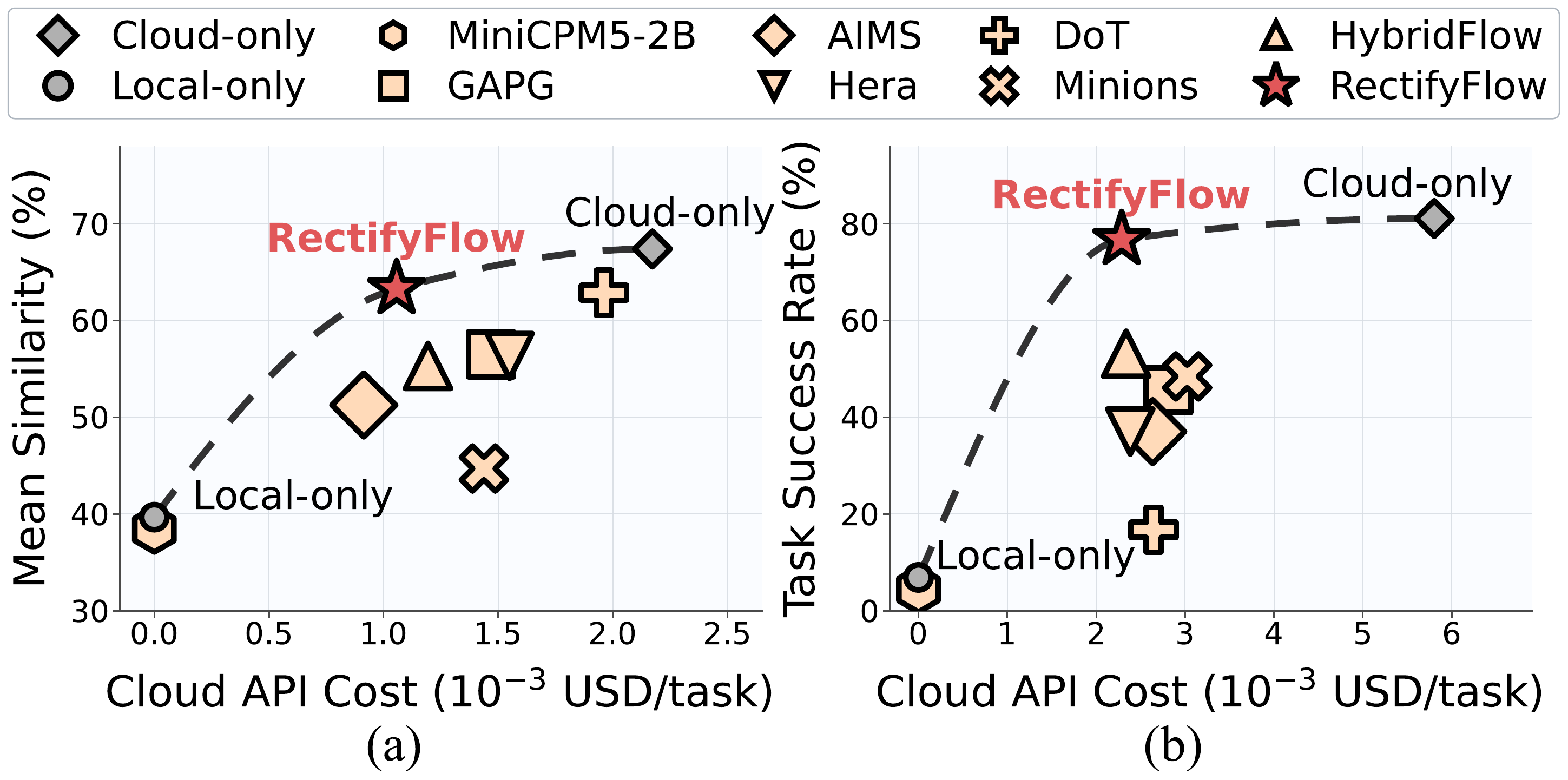}
    \caption{\texttt{RectifyFlow} achieves a favorable
    quality--cost trade-off on both datasets.}
    \label{fig:performance_cost_tradeoff}
    \vspace{-20pt}
\end{figure}

Existing edge--cloud collaboration methods typically follow two paradigms: iterative model routing~\citep{liu2026aims, zhang2026hera} and subtask allocation~\citep{shao2025division, dong2025hybridflow}. The former progressively determines whether each step should be processed by an edge SM or a cloud LLM during execution, while the latter first decomposes a task into multiple subtasks and then assigns appropriate models to different subtasks. Despite their demonstrated effectiveness~\citep{dong2025hybridflow}, dynamic dependencies in tool use introduce limitations when applying these methods to tool-use agents: \texttt{(L1)} Intermediate tool outputs make subsequent operations and their complexity difficult to anticipate, requiring frequent edge--cloud interactions during execution. This increases cloud invocation overhead and limits the achievable reduction in cost. \texttt{(L2)} Assigning more execution to edge-side SMs can reduce cloud usage, but their lower decision reliability may introduce latent errors into interdependent tool operations~\citep{li2025generator, ye2025toolhop}. Such errors may remain latent until they affect subsequent dependent operations, requiring additional cloud-side correction or re-execution and increasing overall cost.

To address these limitations, we propose \texttt{RectifyFlow}, a novel cost-efficient edge--cloud collaborative agent framework for tool use. Specifically, inspired by the Plan-and-Execute paradigm~\citep{pmlr-v267-erdogan25a,xu2023rewoo}, we leverage a cloud LLM to generate multi-step execution plans in advance and delegate their execution to an edge-side SM, thereby reducing frequent edge--cloud interactions. Meanwhile, the generated plans provide execution guidance for SMs, constraining their execution process and improving local execution reliability. Together, these designs aim to address the aforementioned limitations, thereby enabling a better quality--cost trade-off. However, realizing this objective still presents two key challenges:
\begin{icompact}
\item \textbf{Providing sufficient execution guidance.} The plan should enable the SM to reliably execute as many steps as possible under limited reasoning capability. However, tool outcomes are unavailable during planning, requiring the plan to capture operational dependencies while leaving runtime decisions to the SM. Insufficient guidance increases the SM’s reasoning burden and error risk, whereas incorrect assumptions may affect subsequent dependent operations.
\item \textbf{Recovering from execution deviations.} Runtime observations may reveal conditions not captured during planning, causing deviations in tool-use tasks. Recovering from such deviations requires identifying their source and affected downstream operations. Without this analysis, replanning may retain invalid decisions or unnecessarily modify valid steps, leading to repeated recovery, redundant execution, and additional cloud invocations.
\end{icompact}
To this end, \texttt{RectifyFlow} introduces two complementary mechanisms: \textit{(i)}~\emph{Dual-View Plan Construction}, where the cloud LLM captures tool dependencies in a DAG-based dependency view and derives a linear execution view to guide reliable edge-side execution with fewer cloud interactions. \textit{(ii)}~\emph{Dependency-aware Plan Rectification}, where \texttt{RectifyFlow} performs dependency-aware rectification when edge execution deviates by localizing the deviation source and its downstream impact, and then selectively patches only the affected nodes. This preserves valid execution results and avoids unnecessary replanning, redundant execution, and additional LLM invocations. As shown in Fig.~\ref{fig:performance_cost_tradeoff}, extensive experiments against nine representative baselines show that \texttt{RectifyFlow} achieves the best observed quality--cost trade-off among the compared methods, retaining about 93\% of cloud-only performance while reducing API cost by about 56\% on average.

\section{Related Work}

\para{Tool-Using Agents.}
Tool-using agents augment LLMs with external tools for complex task execution~\citep{DBLP:conf/iclr/QinLYZYLLCTQZHT24, lu2025toolsandbox}. Recent studies further improve tool selection, invocation, and multi-step execution through structured tool representations and reinforcement learning~\citep{DBLP:conf/nips/QianAHWCHTJ25, DBLP:conf/iclr/WangHJWB025, DBLP:conf/iclr/Liu0ZHYL0GLY0WN25}. However, these methods primarily focus on improving the tool-use capability of individual models and rely on cloud LLMs for strong task performance, incurring substantial monetary costs.

\para{Edge--Cloud Collaboration for LLM Agents.}
Edge--cloud collaboration aims to balance performance and cost through model routing and task allocation. RouteLLM learns query routing policies from preference data~\citep{ong2025routellm}, while DoT, AIMS, and Minions optimize subtask allocation or cloud--edge coordination through dependency analysis and local processing~\citep{shao2025division,liu2026aims,narayan2025cost}. HybridFlow and Hera further explore dependency-aware routing and cost-aware optimization for efficient collaboration~\citep{dong2025hybridflow,zhang2026hera}.  \textcolor{black}{EcoAgent extends device--cloud collaboration to mobile GUI automation through on-device verification and compressed visual feedback, reducing communication and resource overhead~\citep{yi2026ecoagent}.} However, as shown in~\S\ref{sec-exp}, these methods mainly target static reasoning scenarios and remain challenged by tool-use tasks with complex dependencies.

\para{Plan-and-Execute Methods.}
Existing planning and execution methods improve agent execution accuracy through explicit execution guidance and error recovery. ReAct~\citep{yao2022react}, ReWOO~\citep{xu2023rewoo}, and LLMCompiler~\citep{kim2023llm} enhance reasoning, planning efficiency, and tool scheduling. \textcolor{black}{ATG further employs DAG-based task decomposition and parallel execution, with minimal subgraph repair upon failures~\citep{zhang2026atomic}, while SPIN improves plan executability through DAG validation and simulator--critic-based early stopping~\citep{ozaki2026spin}.} Plan-and-Act~\citep{pmlr-v267-erdogan25a} and AgentFlow~\citep{li2026flow} further optimize planning through replanning and learning. For execution recovery, AdaPlanner~\citep{sun2023adaplanner} refines plans using feedback, and ADaPT~\citep{prasad2024adapt} recursively decomposes failed subtasks for continued execution. However, applying these methods to edge--cloud collaborative tool use remains challenging due to plan uncertainty in dynamic environments and the need for precise, low-cost plan correction.

\section{Problem Formulation}
\label{sec:problem}

We consider tool-use tasks where an agent $\mathcal M$ completes a user task $q$ by iteratively selecting tools from a candidate set $\mathcal T$ and constructing their arguments $\mathbf a_t$ based on interaction history $h_t$: $(u_t,\mathbf a_t)=\mathcal M(q,h_t)$. Each tool invocation produces feedback that is appended to the history for subsequent decisions, forming an iterative tool-use process. To reduce the high API cost of repeated cloud LLM calls, we consider an edge--cloud collaborative agent consisting of a cloud LLM $\mathcal M_{\mathrm C}$ and an edge-side SM $\mathcal M_{\mathrm E}$, where $\mathcal M_{\mathrm C}$ first generates an initial plan $\mathcal P^{(0)}$ for task $q$ and $\mathcal M_{\mathrm E}$ executes it locally based on the plan and interaction history.

Despite this arrangement, tool outcomes and environment changes remain unknown during cloud-side planning, which may invalidate planning assumptions and cause execution deviations. Meanwhile, the limited capability of the edge SM makes reliable execution challenging. The first problem is therefore to construct a plan that captures task dependencies while providing sufficient execution guidance for $\mathcal M_{\mathrm E}$. We denote such a plan as $\mathcal P^{(0)}=(p_1,\ldots,p_{n_0})$, 
where each $p_r\in\mathcal P^{(0)}$ is a planned step node that provides the edge SM with explicit execution constraints and task-relevant information, thereby enabling reliable plan-guided execution.

Correspondingly, the second problem is to localize execution deviations and selectively rectify affected plan components. When the edge SM cannot proceed, it reports execution evidence $\xi_\ell$ to the cloud LLM, which identifies the deviation source, determines the affected node set $\mathcal R \subseteq \{p_1,\ldots,p_{n_0}\}$, and generates a selective rectification $\delta$ that updates affected nodes to obtain the revised plan $\mathcal P^{(1)}$. The edge model then resumes execution with the updated plan, and the process iterates until task completion or the predefined limit is reached.

Our goal is to address these two problems and achieve an effective quality--cost trade-off in tool-use tasks. We measure this trade-off by task quality $Q=\mathbb{E}_{q}[\mathrm{Score}(q)]$ and cloud API cost $C=\mathbb{E}_{q}[C_{\mathrm{cloud}}(q)]$. Ideally, $Q$ approaches the quality of Cloud-only execution (only $\mathcal M_{\mathrm C}$), while $C$ approaches the cost of Local-only execution (only $\mathcal M_{\mathrm E}$).

\section{\texttt{RectifyFlow}}
\label{sec}

\subsection{Overview}

\begin{figure*}[t!]
    \centering
    \includegraphics[width=0.8\linewidth]{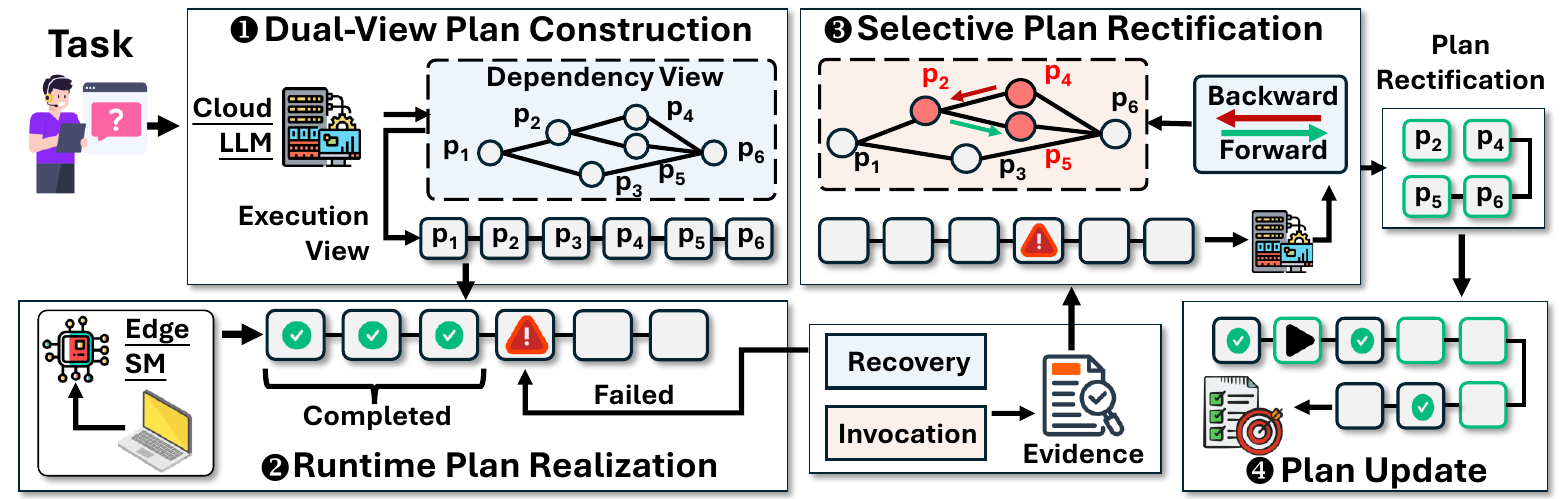}
    \caption{\textbf{Overview of \texttt{RectifyFlow}.}}
    \label{fig:overview}
    \vspace{-5pt}
\end{figure*}

We propose \texttt{RectifyFlow}, a cost-efficient edge--cloud collaborative agent framework for tool use, as illustrated in Fig.~\ref{fig:overview}. \ding{182} \texttt{RectifyFlow} first performs Dual-View Plan Construction: the cloud LLM organizes the required tool operations and their dependencies into a DAG-based \textit{dependency view}, and derives a linear \textit{execution view} to guide reliable edge-side execution. \ding{183} The edge SM follows the execution view sequentially, grounding arguments and invoking applicable tools based on runtime observations. It performs bounded local recovery for recoverable argument errors; when execution cannot be restored locally, it sends the execution context and interruption evidence to the cloud LLM. \ding{184} The cloud LLM performs dependency-aware plan rectification by tracing backward from the interrupted node to localize the deviation source, then analyzing its downstream dependencies to determine the candidate reconsideration scope and selectively revise affected nodes. \ding{185} Finally, the cloud LLM returns the revised plan and execution instruction. The edge SM updates its local view, preserves valid results, and resumes execution from the specified point. The process iterates until task completion.

\subsection{Dual-View Plan-Guided Edge--Cloud Execution}
In this section, our goal is to construct a plan that enables reliable edge SM execution with limited cloud intervention. Rule-based executors handle runtime variations through predefined logic with adaptation limited to the cases covered by their rules~\citep{kim2023llm}, whereas edge SMs can leverage plan guidance and feedback to adapt tool arguments and recover from minor execution errors. However, their limited reasoning capability requires explicit execution constraints. We therefore introduce a Dual-View Plan that provides step-wise guidance for execution.

\para{Dual-View Plan Construction.}
Tool-use tasks often involve interdependent operations, with earlier tool outputs or state changes constraining subsequent actions. We capture these dependencies with a  directed acyclic graph (DAG)~\citep{ye2025toolhop}. Given a user task $q$, the cloud LLM $\mathcal M_{\mathrm C}$ selects task-relevant tools $\mathcal U\subseteq\mathcal T$ and constructs an initial plan as a dependency-annotated DAG: $\mathcal G^{(0)}=\left(\{p_1,\ldots,p_{n_0}\},E^{(0)}\right)$. This graph serves as the plan's \textit{dependency view}, representing the planned tool operations and their inferred dependencies. Each node $p_r \in \mathcal G^{(0)}$ specifies a semantic objective $d_r$ and a selected tool $u_r\in\mathcal U$ for achieving it, while $E^{(0)}$ records the data, state, and control dependencies among operations. 

\begin{figure}[t]
    \centering
    \begin{minipage}{0.93\columnwidth}
    \begin{tcolorbox}[
        width=\linewidth,
        colback=white,
        colframe=gray!55,
        fontupper=\scriptsize,
        boxrule=0.45pt,
        arc=1mm,
        left=3pt,
        right=3pt,
        top=3pt,
        bottom=3pt,
        boxsep=1pt,
        before skip=0pt,
        after skip=0pt
    ]
    \raggedright
    \setlength{\tabcolsep}{0pt}
    \renewcommand{\arraystretch}{1.12}

    \textbf{Task.}
    Check Beijing's weather on $D$; if rain is forecast,
    set a 9 a.m. umbrella reminder.

    \smallskip
    \textbf{Node $p_1$:}\par
    \begin{tabularx}{\linewidth}{
        @{}l@{\hspace{3pt}}>{\raggedright\arraybackslash}X@{}
    }
    $d_1$: & Retrieve the weather forecast. \\

    $u_1$: &
    \texttt{get\_weather}
    (\texttt{city}; \texttt{date}) \\

    $\theta_1$: &
    Set \texttt{city} to Beijing;
    format $D$ as \texttt{YYYY-MM-DD}
    for \texttt{date}. \\

    $\phi_1$: &
    $\varnothing$ (unconditional).
    \end{tabularx}

    \textbf{Outputs:} \texttt{date}; \texttt{forecast}

    \smallskip
    \textbf{Node $p_2$:}\par
    \begin{tabularx}{\linewidth}{
        @{}l@{\hspace{3pt}}>{\raggedright\arraybackslash}X@{}
    }
    $d_2$: &
    Remind the user to bring an umbrella. \\

    $u_2$: &
    \texttt{create\_reminder}
    (\texttt{time}; \texttt{message}) \\

    $\theta_2$: &
    Format $p_1[\texttt{date}]$ and 09:00
    as \texttt{YYYY-MM-DD HH:mm} for
    \texttt{time}. Set \texttt{message}
    to an umbrella reminder with a brief
    summary of $p_1[\texttt{forecast}]$. \\

    $\phi_2$: &
    $p_1[\texttt{forecast}]$
    indicates rain.
    \end{tabularx}

    \smallskip
    {\centering\textbf{\ldots}\par}
    \end{tcolorbox}
    \end{minipage}
    \vspace{-8pt}
\end{figure}
The dependency view $\mathcal G^{(0)}$ captures operation relationships but does not specify how the edge SM should execute each operation under runtime conditions. Without explicit guidance, the SM must infer dependencies and track execution states, leading to long contexts that strain its limited capacity and increase hallucination risk. \texttt{RectifyFlow} therefore constructs a linear \textit{execution view} $\mathcal P^{(0)}=(p_1,\ldots,p_{n_0})$ by selecting a valid topological order from $\mathcal G^{(0)}$. It guides $\mathcal M_{\mathrm E}$ through step-wise execution with explicit dependency information.

In the execution view, \texttt{RectifyFlow} maps the dependencies in $E^{(0)}$ into output references, argument-grounding specifications, and execution criteria, which respectively encode required tool outputs, guide argument construction, and enable $\mathcal M_{\mathrm E}$ to select applicable nodes based on tool feedback:
% \begin{icompact}

\noindent\textbullet\enspace\textbf{Output references.}
    If operation $p_r$ depends on output field $f$ from a preceding operation $p_i$, the dependency is represented in $p_r$ by the symbolic reference $p_i[f]$. After $p_i$ is executed, its result is stored in the binding map $\mathcal B$, allowing $\mathcal M_{\mathrm E}$ to directly retrieve $\mathcal B(p_i[f])$ when executing $p_r$. This enables required but unavailable information to be specified in advance, supporting continuous guidance throughout execution.

\noindent\textbullet\enspace\textbf{Argument grounding.}
    $\mathcal M_{\mathrm C}$ further generates an argument-grounding specification $\theta_r$ for each node $p_r$, describing how to construct the arguments of tool $u_r$ from the task information and outputs of preceding nodes in the execution view. At runtime, $\mathcal M_{\mathrm E}$ follows $\theta_r$ and uses the preceding-node outputs in $\mathcal B$, together with the semantic objective $d_r$, to instantiate the concrete tool arguments $\mathbf a_r$.

\noindent\textbullet\enspace\textbf{Execution criteria.}
    $\mathcal M_{\mathrm C}$ generates an execution criterion $\phi_r$ for each branch-dependent node $p_r$, encoding the corresponding branch condition in the dependency view, while $\phi_r$ is left empty for other nodes. At runtime, $\mathcal M_{\mathrm E}$ evaluates $\phi_r$ using the results recorded in $\mathcal B$. If the condition is not satisfied, $p_r$ is skipped and execution proceeds to the next node $p_{r+1}$.
% \end{icompact}

Combining these components, each executable node in the execution view is represented as:
\begin{equation}
 p_r=(d_r,u_r, \theta_r,\phi_r),\quad p_r\in\mathcal P^{(0)}. 
\end{equation}
We jointly represent the complementary views as
$\Pi^{(0)}=(\mathcal G^{(0)},\mathcal P^{(0)})$.
While $\mathcal P^{(0)}$ provides execution order and node-level guidance for $\mathcal M_{\mathrm E}$, $\mathcal G^{(0)}$ guides cloud-side rectification by localizing affected dependencies and avoiding unnecessary updates and re-execution (see~\S\ref{sec-rec}). Since $\mathcal G^{(0)}$ may also contain errors, both views are updated consistently during rectification.

\para{Runtime Plan Realization with Conditional Cloud Invocation.} After receiving the initial dual-view plan $\Pi^{(0)}$, $\mathcal M_{\mathrm E}$ sequentially executes only $\mathcal P^{(0)}$, while retaining $\mathcal G^{(0)}$ for subsequent cloud-side rectification. For each node $p_r$, $\mathcal M_{\mathrm E}$ first evaluates $\phi_r$. If $\phi_r$ is empty or satisfied, it instantiates $\mathbf a_r=\mathcal M_{\mathrm E}(d_r,u_r,\theta_r,\mathcal B)$ and invokes $u_r$; otherwise, $p_r$ is skipped. The outputs of each executed node are recorded in $\mathcal B$, while $h_r$ maintains the interaction history up to $p_r$, including tool calls, arguments, observations, and recovery outcomes.

When tool $u_r$ reports invalid arguments $\mathbf a_r$, such as missing fields, malformed formats, or incompatible values, $\mathcal M_{\mathrm E}$ attempts local recovery to obtain $\widetilde{\mathbf a}_r$ by reinterpreting $\theta_r$ and the tool specification to identify formatting or computation errors. The cloud model $\mathcal M_{\mathrm C}$ is invoked when \textit{(i)} feedback at the interruption reveals missing or incorrect plan nodes that block further execution, or \textit{(ii)} $\mathcal M_{\mathrm E}$ fails to complete the current node within the predefined recovery budget. In either case, $\mathcal M_{\mathrm C}$ performs dependency-aware plan rectification based on the accumulated execution evidence.

To support plan rectification by $\mathcal M_{\mathrm C}$, $\mathcal M_{\mathrm E}$ provides the following revision context:
\begin{equation}
\chi
=\left(
\Pi^{(0)},
\mathcal B,
h,
\xi
\right),
\end{equation}
where interruption evidence $\xi_\ell$ identifies the interrupted node and summarizes the corresponding tool feedback and recovery results. 

\subsection{Dependency-aware Plan Rectification}
\label{sec-rec}
\para{Backward Deviation Localization.}
When $\mathcal M_{\mathrm C}$ receives the evidence $\chi$, where $\xi$ identifies $p_r$ as the interrupted node, \textcolor{black}{\texttt{RectifyFlow} first locates the interrupted node $p_r$ in the initial dependency graph $\mathcal G^{(0)}$ and examines its corresponding planned operation in $\mathcal P^{(0)}$ against the observed outputs in $\mathcal B$ and interaction history $h$. It then traces backward along the predecessor paths of $p_r$ in $\mathcal G^{(0)}$, with the search constrained by the evidence $\chi$ and interaction history $h$. At each candidate node, it examines whether an erroneous operation caused an incorrect output, and continues tracing backward until no earlier node on the traced paths is supported as erroneous, the earliest such node is identified as the deviation source $p_s$.} By preserving $\mathcal G^{(0)}$ as the dependency reference, \texttt{RectifyFlow} avoids repeated dependency reconstruction from $\mathcal P^{(0)}$, reducing cloud reasoning overhead and preventing inconsistent dependency updates during successive rectifications:
\begin{equation}
p_s
=
\mathcal M_{\mathrm C}
\bigl(\chi_\ell, p_r\bigr),
\qquad
p_s \leadsto^{*} p_r ,
\end{equation}
where $\leadsto^{*}$ denotes reflexive reachability in the dependency view. $p_s$ denotes the earliest deviation source that explains the observed inconsistency. It may correspond to an existing node in $\mathcal P^{(0)}$, or a missing dependency node revealed by execution feedback. In the latter case, $\mathcal M_{\mathrm C}$ augments the dependency structure by introducing the missing node and establishing its relation to $p_r$ before subsequent rectification.

\para{Forward Impact Analysis.}
After identifying the deviation source $p_s$, \texttt{RectifyFlow} performs forward impact analysis over the dependency structure. Although the deviation is observed at the interrupted node $p_r$, the underlying issue at $p_s$ may invalidate the execution guidance of subsequent unexecuted nodes in the original plan $\Pi^{(0)}$. Therefore, \texttt{RectifyFlow} identifies all downstream nodes that depend on $p_s$ in the dependency view as candidates for reconsideration:
\begin{equation}
\mathcal R
=
\left\{
p_j\in\mathcal P^{(\ell)}
\mid
p_s\leadsto^{*}p_j
\right\}.
\end{equation}
\para{Selective Plan Rectification.} 
The candidate scope $\mathcal R_\ell$ identifies nodes whose execution may be affected by the deviation. However, modifying these nodes alone may not fully restore execution consistency, since previously executed operations may have introduced environment changes recorded in the interaction history $h$. Therefore, $\mathcal M_{\mathrm C}$ jointly considers the dependency-constrained scope $\mathcal R$ and the observed state changes in $h$ to generate a structured rectification $\delta$:
\begin{equation}
\delta
=
\mathcal M_{\mathrm C}
\left(
\Pi^{(0)},
\mathcal R_\ell,h
\right).
\end{equation}
where $\delta$ denotes a rectification patch consisting of the nodes selected for plan modification and state-consistency recovery, \ie, $\delta=(\delta^{plan},\delta^{state})$. The plan-level rectification $\delta^{plan}$ is a subset of nodes selected from the candidate scope $\mathcal R$ that require modification to restore execution consistency, while preserving unaffected nodes. \textcolor{black}{The state-consistency rectification $\delta^{state}$ adds recovery steps for side effects recorded in $h$, either restoring reversible state changes through compensating tool operations or invalidating incorrect result bindings and querying them again.} Based on $\delta$, the initial plan is updated to obtain the rectified plan $\Pi^{(1)}$.

\textcolor{black}{Overall, \texttt{RectifyFlow} dynamically refines the dual-view plan based on execution feedback by updating affected operations and dependency relations while preserving unaffected operations and valid results, thereby reducing unnecessary replanning.}

Once rectification is complete, $\mathcal M_{\mathrm C}$ sends the updated dual-view plan $\Pi^{(1)}$ together with an execution instruction to $\mathcal M_{\mathrm E}$. The instruction specifies how to resume execution, including the starting node, nodes that have been successfully completed and can be preserved, and nodes requiring re-execution after rectification. Based on the updated plan and execution instruction, $\mathcal M_{\mathrm E}$ performs plan realization again, while retaining unaffected nodes and valid execution results. This process iterates over multiple rectification rounds until the task is completed or the execution terminates.

\section{Experiment}
\label{sec-exp}
\subsection{Experimental Setup}

\begin{table*}[t]
    \centering
    \caption{Average performance and cloud API cost on BFCL and ToolSandbox.}
    \label{tab:main_results}
    \large
    \setlength{\tabcolsep}{6pt}
    \resizebox{0.8\textwidth}{!}{%
    \begin{tabular}{@{}ccccccc@{}}
        \toprule
        \multirow{3}{*}{\textbf{Methods}}
        & \multicolumn{3}{c}{\textbf{BFCL}}
        & \multicolumn{3}{c}{\textbf{ToolSandbox}} \\
        \cmidrule(lr){2-4}
        \cmidrule(lr){5-7}

        & \shortstack{\textbf{Avg. Perf.}$\uparrow$\\($\times 10^{-2}$)}
        & \shortstack{\textbf{API Cost}$\downarrow$\\($\times 10^{-3}$ \$)}
        & \shortstack{\textbf{vs. Cloud-only}\\Perf.$\uparrow$ / Cost$\downarrow$}
        & \shortstack{\textbf{Avg. Perf.}$\uparrow$\\($\times 10^{-2}$)}
        & \shortstack{\textbf{API Cost}$\downarrow$\\($\times 10^{-3}$ \$)}
        & \shortstack{\textbf{vs. Cloud-only}\\Perf.$\uparrow$ / Cost$\downarrow$} \\
        \midrule

        Cloud-only
        & 81.09 & 5.803 & 100.00\% / 100.00\%
        & 70.65 & 2.173 & 100.00\% / 100.00\% \\

        Local-only
        & 6.88 & 0.000 & 8.48\% / 0.00\%
        & 38.26 & 0.000 & 54.16\% / 0.00\% \\
        \midrule

        MiniCPM5-2B
        & 4.38 & 0.000 & 5.39\% / 0.00\%
        & 38.20 & 0.000 & 54.07\% / 0.00\% \\

        GAPG
        & 45.63 & 2.809 & 56.26\% / 48.41\%
        & 59.95 & 1.469 & 84.85\% / 67.59\% \\

        AIMS
        & 37.03 & 2.635 & 45.66\% / 45.41\%
        & 53.90 & 0.914 & 76.30\% / 42.06\% \\

        Hera
        & 37.03 & 2.383 & 45.66\% / 41.06\%
        & 58.78 & 1.550 & 83.20\% / 71.35\% \\

        DoT
        & 16.72 & 2.646 & 20.62\% / 45.60\%
        & 66.70 & 1.962 & 94.41\% / 90.28\% \\

        Minions
        & 48.44 & 3.023 & 59.73\% / 52.10\%
        & 44.59 & 1.438 & 63.11\% / 66.15\% \\

        HybridFlow
        & 53.13 & 2.337 & 65.51\% / 40.27\%
        & 55.85 & 1.194 & 79.05\% / 54.94\% \\

        \midrule
        \textbf{\texttt{RectifyFlow}}
        & \textbf{76.72} & \textbf{2.286}
        & \textbf{94.61\% / 39.39\%}
        & \textbf{64.83} & \textbf{1.057}
        & \textbf{91.77\% / 48.64\%} \\

        \bottomrule
    \end{tabular}%
    }
\end{table*}

\begin{figure*}[t!]
    \centering
    \includegraphics[width=0.9\linewidth]{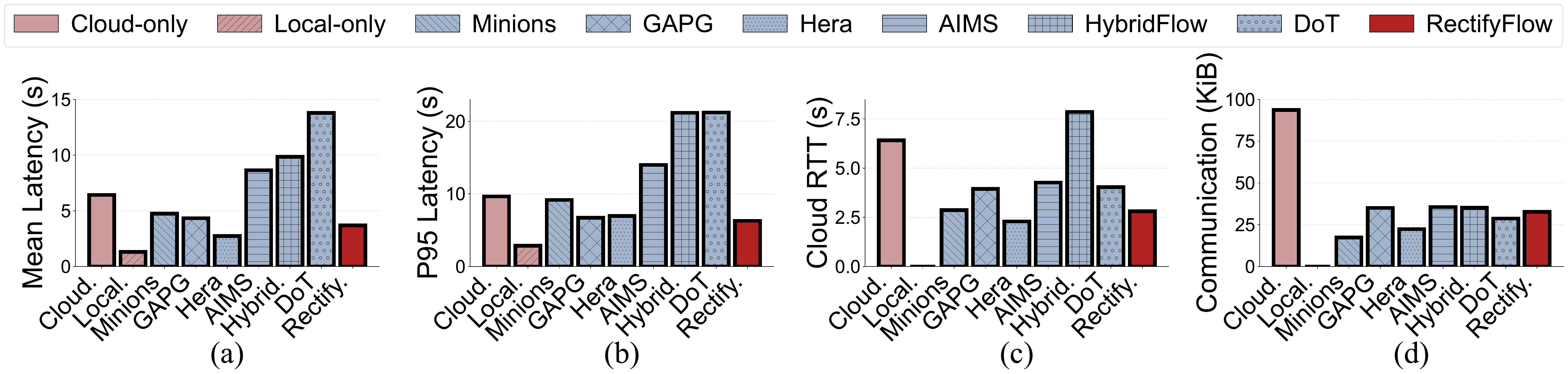}
    \caption{Comparison of latency and communication overhead across different methods.}
    \label{fig:cloud-cost}
    \vspace{-5pt}
\end{figure*}

\para{Datasets and Splits.} We evaluate \texttt{RectifyFlow} on two tool-use benchmarks: ToolSandbox~\citep{lu2025toolsandbox} and BFCL-V4~\citep{patil2025berkeley}. ToolSandbox is designed for stateful, multi-turn tool-use scenarios and contains 1,032 tool-use tasks. BFCL-V4 includes 800 multi-turn function-calling samples covering four categories. For baselines requiring training, we randomly sample tasks from each category to construct training and test splits. Specifically, ToolSandbox is divided into 206 training tasks and 826 test tasks, while BFCL-V4 is divided into 160 training tasks and 640 test tasks. All methods are evaluated on the same test sets, whereas \texttt{RectifyFlow} requires no additional training and is directly evaluated in the test phase.

\para{Baselines.} We first include Cloud-only and Local-only as performance boundary baselines. Cloud-only relies entirely on cloud LLMs for reasoning and execution, while Local-only performs all inference using edge-side SMs. We then compare \texttt{RectifyFlow} with nine representative baselines, including edge--cloud collaboration approaches (Hera~\citep{zhang2026hera}, AIMS~\citep{liu2026aims}, Minions~\citep{narayan2025cost}, GAPG~\citep{fang2025bridging}, DoT~\citep{shao2025division}, and HybridFlow~\citep{dong2025hybridflow}), plan-and-execute methods (Plan-and-Act~\citep{pmlr-v267-erdogan25a} and ReWOO~\citep{xu2023rewoo}), and MiniCPM5-2B~\citep{minicpm4}, an edge-oriented agent model used to examine the impact of stronger SM capabilities on tool-use performance.

\para{Models and Hyperparameters.} We use DeepSeek-V4-Flash~\citep{xu2026deepseek} as the default cloud LLM and Qwen3-8B~\citep{yang2025qwen3} as the default edge-side SM. To evaluate the generality of \texttt{RectifyFlow}, we further consider different edge models, including Qwen3-1.7B~\citep{yang2025qwen3}, Qwen3-4B~\citep{yang2025qwen3}, and Llama-3-8B-Instruct (Q4\_K\_M)~\citep{grattafiori2024llama}, as well as GPT-5.6-Terra as the cloud LLM. For hyperparameter settings, we set the maximum local recovery budget of the edge SM to one attempt, balancing edge computation overhead and execution reliability.

\para{Metrics.} For ToolSandbox, we adopt its official similarity score, which measures the consistency between execution trajectories and target states through milestone completion and final task achievement. For BFCL-V4, we use the official task success rate. Both metrics are denoted as \textbf{Avg. Perf.} for unified comparison. \textcolor{black}{API cost refers to cloud-side inference expenditure and is estimated in USD from recorded input/output tokens and official model pricing, following prior work~\citep{narayan2025cost}.} For system overhead, we report latency, communication volume, RTT, and P95 latency. RTT measures cumulative edge--cloud round-trip communication time, while P95 latency captures tail execution behavior caused by unstable or repeated interactions.

All edge-side components are deployed on a single PC with an NVIDIA RTX 4090 GPU. Unless stated otherwise, models use default configurations without fine-tuning. We report the mean results over three runs. \textcolor{black}{For simplicity, cache-hit input tokens are not separately accounted for; a cache-aware analysis in Appendix~\ref{sec:cache_overhead} confirms that the main conclusions remain unchanged.} Detailed dataset and baseline settings are provided in Appendix~\ref{sec:appendix_dataset_baseline}.

\begin{table*}[t!]
    \centering
    \caption{Performance and cloud API cost of \texttt{RectifyFlow}
    with different edge models.}
    \label{tab:RectifyFlow_edge_models}
    \large
    \setlength{\tabcolsep}{6pt}
    \resizebox{0.77\textwidth}{!}{%
    \begin{tabular}{@{}c*{6}{c}@{}}
        \toprule

        \multirow{3}{*}{\textbf{Edge Model}}
        & \multicolumn{3}{c}{\textbf{ToolSandbox}}
        & \multicolumn{3}{c}{\textbf{BFCL}} \\

        \cmidrule(lr){2-4}
        \cmidrule(lr){5-7}

        &
        \shortstack{\textbf{Avg. Perf.}$\uparrow$\\
        ($\times 10^{-2}$)}
        &
        \shortstack{\textbf{API Cost}$\downarrow$\\
        ($\times 10^{-3}$ \$)}
        &
        \shortstack{\textbf{vs. Cloud-only}\\
        Perf.$\uparrow$ / Cost$\downarrow$}
        &
        \shortstack{\textbf{Avg. Perf.}$\uparrow$\\
        ($\times 10^{-2}$)}
        &
        \shortstack{\textbf{API Cost}$\downarrow$\\
        ($\times 10^{-3}$ \$)}
        &
        \shortstack{\textbf{vs. Cloud-only}\\
        Perf.$\uparrow$ / Cost$\downarrow$}
        \\

        \midrule

        Cloud-only
        & 70.65
        & 2.173
        & 100.00\% / 100.00\%
        & 81.09
        & 5.803
        & 100.00\% / 100.00\%
        \\

        \midrule

        Qwen3-1.7B
        & 64.23
        & 1.085
        & 90.91\% / 49.93\%
        & 75.63
        & 2.325
        & 93.27\% / 40.07\%
        \\

        Qwen3-4B
        & \textbf{65.96}
        & 1.167
        & \textbf{93.36\%} / 53.70\%
        & 73.44
        & 2.448
        & 90.57\% / 42.19\%
        \\

        Qwen3-8B
        & 64.83
        & 1.057
        & 91.76\% / 48.64\%
        & \textbf{76.72}
        & \textbf{2.286}
        & \textbf{94.61\% / 39.39\%}
        \\

        Llama3-8B
        & 65.64
        & \textbf{1.043}
        & 92.91\% / \textbf{48.00\%}
        & 76.41
        & 2.306
        & 94.23\% / 39.74\%
        \\

        \bottomrule
    \end{tabular}%
    }
\end{table*}

\begin{table*}[t]
    \centering
    \caption{Performance and cloud API cost comparison with Plan-and-Execute methods.}
    \label{tab:plan_execute_results}
    \large
    \setlength{\tabcolsep}{6pt}
    \resizebox{0.77\textwidth}{!}{%
    \begin{tabular}{@{}ccccccc@{}}
        \toprule

        \multirow{3}{*}{\textbf{Methods}}
        & \multicolumn{3}{c}{\textbf{ToolSandbox}}
        & \multicolumn{3}{c}{\textbf{BFCL}} \\

        \cmidrule(lr){2-4}
        \cmidrule(lr){5-7}

        &
        \shortstack{\textbf{Avg. Perf.}$\uparrow$\\($\times10^{-2}$)}
        &
        \shortstack{\textbf{API Cost}$\downarrow$\\($\times10^{-3}$ \$)}
        &
        \shortstack{\textbf{vs. Cloud-only}\\Perf.$\uparrow$/Cost$\downarrow$}
        &
        \shortstack{\textbf{Avg. Perf.}$\uparrow$\\($\times10^{-2}$)}
        &
        \shortstack{\textbf{API Cost}$\downarrow$\\($\times10^{-3}$ \$)}
        &
        \shortstack{\textbf{vs. Cloud-only}\\Perf.$\uparrow$/Cost$\downarrow$}
        \\

        \midrule

        Cloud-only
        & 70.65
        & 2.173
        & 100.00\%/100.00\%
        & 81.09
        & 5.803
        & 100.00\%/100.00\%
        \\

        ReWOO
        & 70.10
        & 2.402
        & 99.22\%/110.54\%
        & 69.22
        & 4.052
        & 85.36\%/69.83\%
        \\

        Plan-and-Act
        & 69.07
        & 2.143
        & 97.76\%/98.62\%
        & 76.41
        & 7.173
        & 94.23\%/123.61\%
        \\

        \midrule

        ReWOO (SM)
        & 61.06
        & 1.704
        & 86.43\%/78.42\%
        & 48.28
        & 2.137
        & 59.54\%/36.83\%
        \\

        Plan-and-Act (SM)
        & 63.14
        & 1.561
        & 89.37\%/71.84\%
        & 44.38
        & 4.197
        & 54.73\%/72.32\%
        \\

        \midrule

        \textbf{\texttt{RectifyFlow}}
        & \textbf{64.83}
        & \textbf{1.057}
        & \textbf{91.76\%/48.64\%}
        & \textbf{76.72}
        & \textbf{2.286}
        & \textbf{94.61\%/39.39\%}
        \\

        \bottomrule
    \end{tabular}%
    }
    % \vspace{-10pt}
\end{table*}

\subsection{Numerical Results}
\para{Performance Comparison.} 
We first evaluate the quality--cost trade-off of \texttt{RectifyFlow} against representative edge--cloud collaboration baselines. As shown in Tab.~\ref{tab:main_results}, \texttt{RectifyFlow} achieves competitive performance with substantially reduced cloud API costs. In BFCL, it reaches 76.72 Avg. Perf., retaining 94.61\% of Cloud-only performance with only 39.39\% of its cost. On ToolSandbox, it achieves 64.83 Avg. Perf. while reducing cost by 51.36\% and preserving 91.77\% of Cloud-only performance. 
Compared with existing approaches, \texttt{RectifyFlow} provides a more favorable quality--cost balance. MiniCPM5-2B eliminates cloud usage but suffers from limited performance, 
while other collaboration methods improve performance at the expense of higher API costs caused by frequent interactions. For example, DoT achieves 66.70 Avg. Perf. on ToolSandbox but requires 1.962$\times10^{-3}$ \$, while \texttt{RectifyFlow} achieves comparable performance with only 1.057$\times10^{-3}$ \$. This advantage stems from \texttt{RectifyFlow}'s ability to reduce redundant cloud interactions while maintaining reliable tool execution.

\para{Latency and Communication Overhead.} To evaluate the practical applicability of \texttt{RectifyFlow}, we further analyze latency and communication overhead under different edge--cloud collaboration strategies. As shown in Fig.~\ref{fig:cloud-cost}, \texttt{RectifyFlow} achieves a lower execution latency while maintaining moderate communication overhead. It reaches 3.68s average latency and 6.29s P95 latency, outperforming methods such as HybridFlow and DoT that rely on frequent cloud decisions. This improvement is enabled by plan-guided execution, where the cloud LLM provides structured guidance in advance, allowing the edge model to execute multiple dependent operations locally with fewer interactions. Meanwhile, \texttt{RectifyFlow} introduces 32.68 KiB/task communication overhead, comparable to other collaboration methods. By triggering cloud-side plan rectification only when local execution becomes unreliable, it balances communication efficiency and execution reliability. Additional edge--side resource analysis shows that \texttt{RectifyFlow} maintains low computational and memory overhead, with detailed results provided in Appendix~\ref{sec:edge_overhead}.

\para{Generalization Analysis.}
We evaluate \texttt{RectifyFlow} under different LLM settings.

\subpara{Edge SM Generalization.} We evaluate \texttt{RectifyFlow} with four edge-side SMs: Qwen3-1.7B, Qwen3-4B, Qwen3-8B, and quantized Llama3-8B. As shown in Tab.~\ref{tab:RectifyFlow_edge_models}, all configurations achieve comparable performance while substantially reducing API costs relative to Cloud-only. These results suggest that \texttt{RectifyFlow}'s quality--cost benefits generalize across the evaluated SMs.

\begin{figure}[t]
    \centering
    \includegraphics[width=0.65\columnwidth]{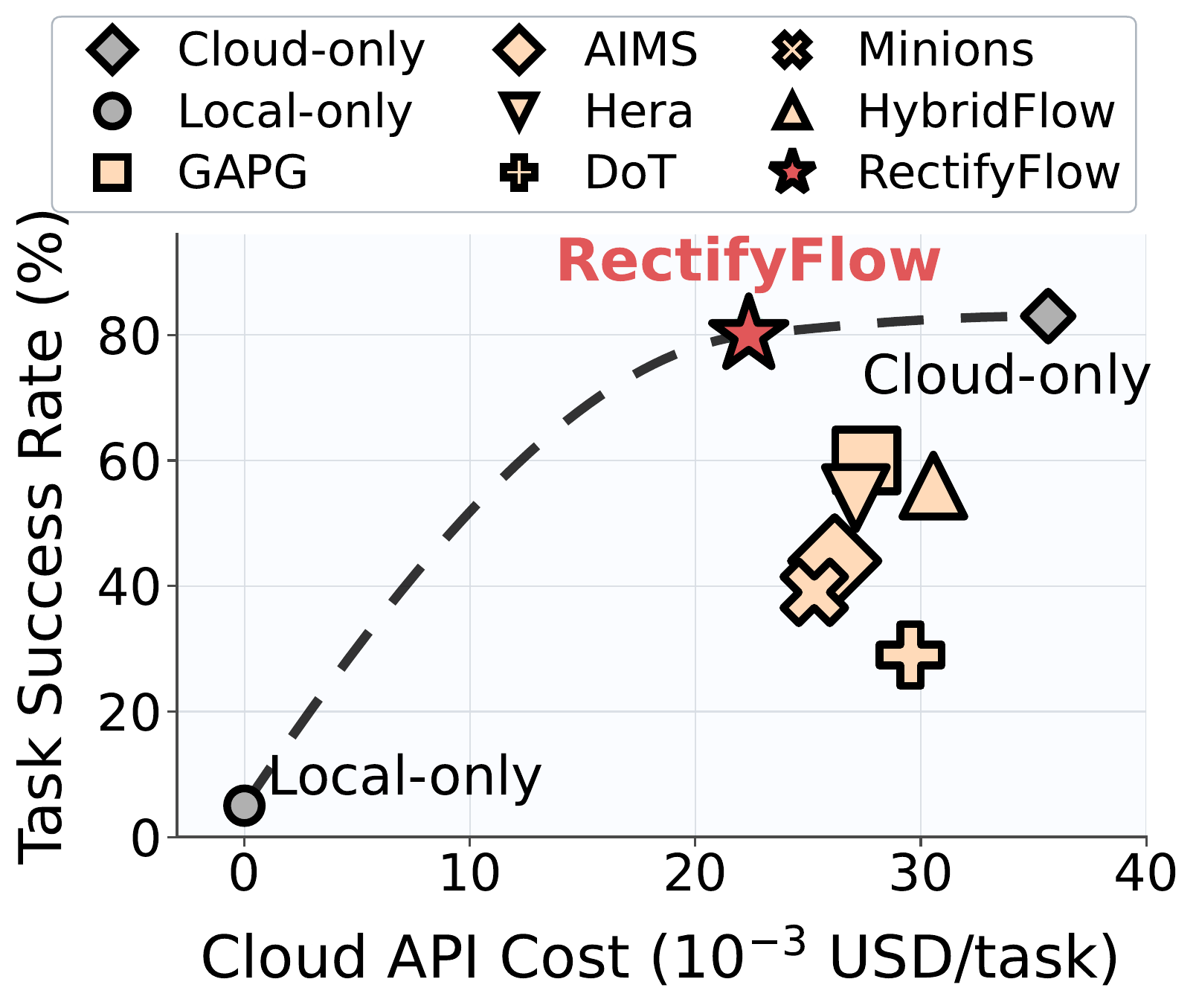}
    \caption{Cost--performance comparison on BFCL.}
    \label{fig:gpt_performance_cost_tradeoff}
    \vspace{-10pt}
\end{figure}
\subpara{Cloud LLM Generalization.}
We further evaluate \texttt{RectifyFlow} with GPT-5.6-Terra as the cloud LLM while keeping the edge model and all framework components unchanged. As shown in Fig.~\ref{fig:gpt_performance_cost_tradeoff}, \texttt{RectifyFlow} consistently achieves a favorable quality--cost trade-off under the new cloud model, approaching the performance of Cloud-only execution while substantially reducing API expenditure. This result indicates that the effectiveness of \texttt{RectifyFlow} does not rely on a specific cloud LLM, but mainly stems from its framework-level design, including dual-view planning and dependency-aware rectification. By separating task-level guidance from execution-time correction, \texttt{RectifyFlow} can effectively exploit different cloud model capabilities while maintaining reliable tool execution. \textcolor{black}{The complete results table, along with detailed latency, communication, and edge-side resource analyses under GPT-5.6-Terra, is provided in Appendix~\ref{sec:edge_overhead},} further demonstrating consistent system efficiency across different cloud configurations.

\para{Comparison with Plan-and-Execute.}
Tab.~\ref{tab:plan_execute_results} compares \texttt{RectifyFlow} with Plan-and-Execute methods adapted to edge--cloud collaboration. We consider cloud-based variants with cloud planning/execution and SM-based variants with cloud planning and edge execution. Cloud-based variants achieve high performance but incur substantial API costs; \eg, Plan-and-Act retains 94.23\% of Cloud-only performance on BFCL with 123.61\% cost. SM-based variants reduce cloud usage but suffer from limited execution capability. These results highlight the challenges of applying Plan-and-Execute to tool-use tasks. \texttt{RectifyFlow} overcomes these limitations through dependency-aware planning and selective rectification.

\begin{figure*}[t]
    \centering
    \makebox[\textwidth][c]{%
        \begin{minipage}[t]{0.60\textwidth}
            \vspace{0pt}
            \centering
            \includegraphics[height=4.3cm]{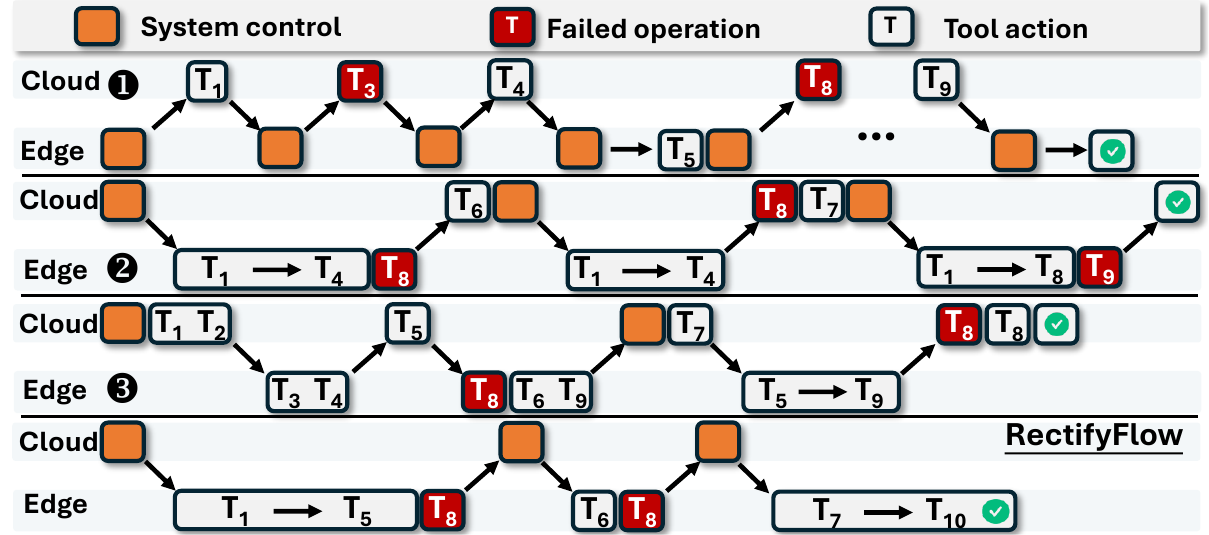}
            \caption{Execution trajectories of different methods.}
            \label{fig:case_study}
        \end{minipage}%
        \begin{minipage}[t]{0.32\textwidth}
            \vspace{0pt}
            \centering
            \includegraphics[height=4.3cm]{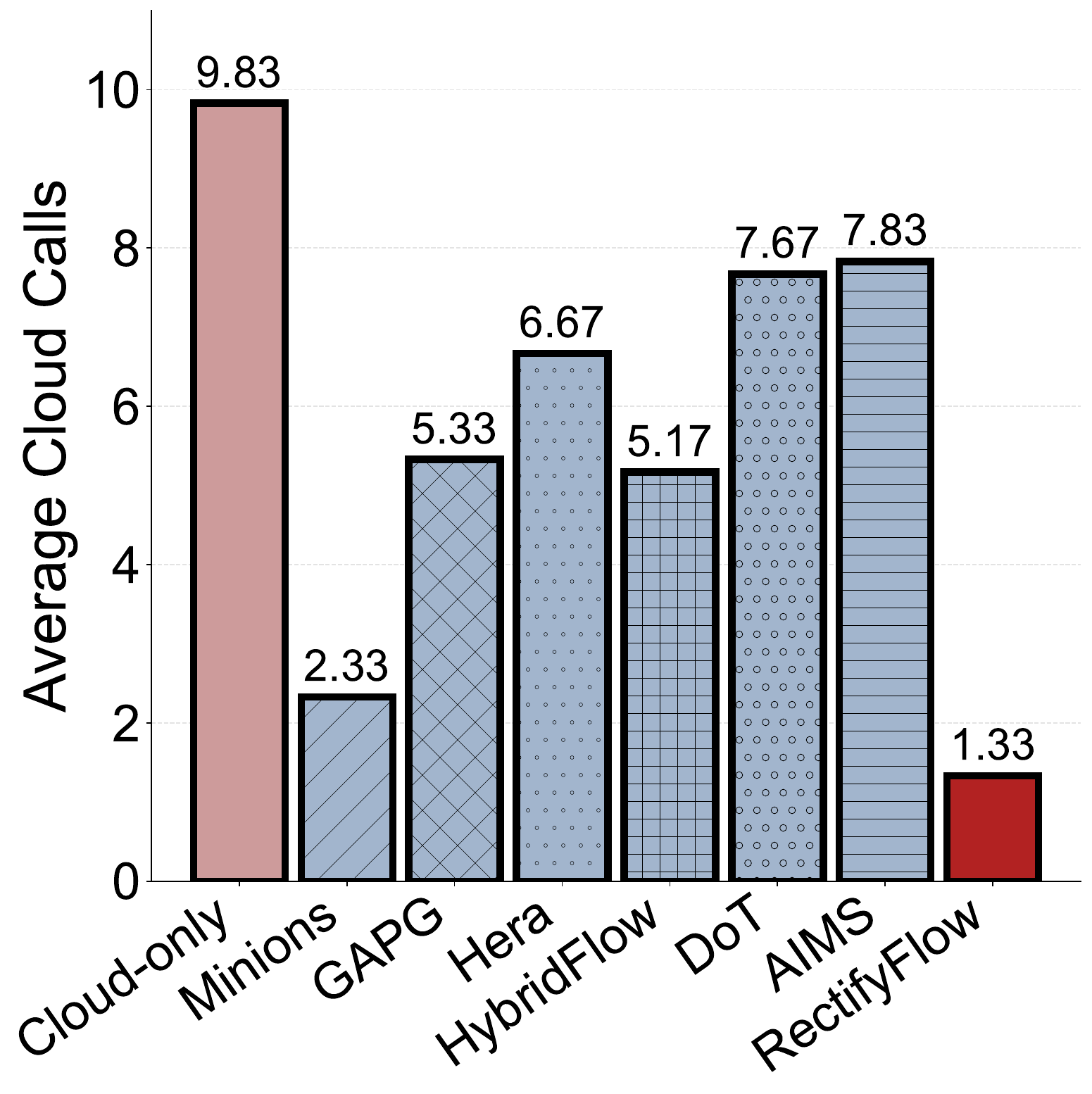}
            \caption{Average cloud LLM calls.}
            \label{fig:cloud_calls}
        \end{minipage}%
    }
\end{figure*}

\para{Case Study.} Fig.~\ref{fig:case_study} presents representative execution trajectories, where \ding{182}, \ding{183} and \ding{184} correspond to DoT, Minions, and HybridFlow, respectively. Existing methods frequently alternate between cloud LLM and edge SM, causing repeated cloud calls and redundant execution. In contrast, \texttt{RectifyFlow} enables continuous local execution through plan guidance and selectively rectifies affected nodes, preserving execution progress with fewer cloud interactions. As shown in Fig.~\ref{fig:cloud_calls}, \texttt{RectifyFlow} requires only 1.33 cloud LLM calls on average, compared with 9.83 calls for Cloud-only, demonstrating that plan-guided execution and dependency-aware rectification effectively reduce cloud overhead while maintaining reliable execution. Detailed analysis of plan quality and rectification effectiveness is provided in Appendix~\ref{sec-PlanQuality}, showing that \texttt{RectifyFlow} progressively improves plan alignment through effective rectification. The prompts are provided in Appendix~\ref{sec-prompt}.
\begin{table}[t]
    \centering
     \color{black}
    \caption{Sensitivity analysis of the local recovery budget.}
    \label{tab:bfcl_recovery_budget}
    \small
    \setlength{\tabcolsep}{6pt}
    \renewcommand{\arraystretch}{1.12}

    \begin{adjustbox}{max width=0.9\linewidth}
        \begin{tabular}{@{}lcccccc@{}}
            \toprule
            \begin{tabular}[c]{@{}c@{}}
                \textbf{Local Budget} \\
                $K$
            \end{tabular}
            & \begin{tabular}[c]{@{}c@{}}
                $0$ \\
                {\scriptsize (No local recovery)}
            \end{tabular}
            & \begin{tabular}[c]{@{}c@{}}
                $1$ \\
                {\scriptsize (Default)}
            \end{tabular}
            & $2$ & $3$ & $4$ & $5$ \\
            \midrule
            \textbf{Avg. Perf.} $\uparrow$ ($\times 10^{-2}$)
            & 73.28 & 76.72 & 74.38 & 76.88 & 77.03 & 76.25 \\
            \bottomrule
        \end{tabular}
    \end{adjustbox}
    \label{tab:sensitivity}
    \vspace{-5pt}
\end{table}

\para{Sensitivity Analysis.}
We investigate how the local recovery budget affects performance on BFCL. \textcolor{black}{As shown in Tab.~\ref{tab:sensitivity}}, introducing one local recovery attempt ($K=1$) improves performance from 73.28\% to 76.72\%, yielding a gain of 3.44 percentage points over the no-recovery setting. Increasing the budget beyond one attempt does not lead to consistent improvements: performance fluctuates across larger budgets, reaching its peak of 77.03\% at $K=4$, only 0.31 percentage points higher than that with $K=1$. This suggests that most of the benefits can be obtained with a single local recovery attempt, while additional retries offer limited marginal gains. This is also consistent with our design, where complex execution deviations are better handled through dependency-aware plan rectification rather than repeated local retries. Therefore, a small local recovery budget is sufficient to achieve effective error handling.

\para{Ablation Study.} We conduct ablation studies to analyze the contributions of Dual-View Plan Construction (DPC) and Dependency-aware Plan Rectification (DPR), with results summarized in \textcolor{black}{Tab.~\ref{tab:ablation}}. 
Removing DPC decreases performance from 64.83 to 50.60 and increases average cloud calls from 1.39 to 2.60, indicating that DPC is crucial for reliable edge execution. Removing DPR (\ie, using full plan updates) maintains comparable performance but increases cloud calls to 1.63 and incurs higher API costs, showing that global updates introduce unnecessary overhead. Overall, DPC reduces cloud dependency through structured execution guidance, while DPR improves correction efficiency through selective plan updates. A fine-grained ablation analysis of components is provided in Appendix~\ref{sec-Ablation}, demonstrating the necessity of each component.
\begin{table}[t!]
    \centering
     \color{black}
    \caption{Ablation study of \texttt{RectifyFlow}.}
    \label{tab:toolsandbox_ablation}
    \small
    \setlength{\tabcolsep}{6pt}
    \renewcommand{\arraystretch}{1.12}

    \begin{adjustbox}{max width=0.95\linewidth}
        \begin{tabular}{@{}lccc@{}}
            \toprule
            \textbf{Variant}
                & \shortstack{\textbf{Avg. Perf.} $\uparrow$\\($\times 10^{-2}$)}
                & \shortstack{\textbf{API Cost} $\downarrow$\\($10^{-3}$ USD/task)}
                & \shortstack{\textbf{Cloud Calls} $\downarrow$\\(per task)} \\
            \midrule
            \texttt{RectifyFlow} & \textbf{64.83} & \textbf{1.057} & \textbf{1.39} \\
            w/o DPC             & 50.60          & 2.052          & 2.60 \\
            w/o DPR             & 61.93          & 1.254          & 1.63 \\
            \bottomrule
        \end{tabular}
    \end{adjustbox}
    \label{tab:ablation}
    \vspace{-5pt}
\end{table}
% Required packages: booktabs

\section{Conclusion}
The paper addressed the high cost of tool-use agents by proposing a new edge--cloud collaborative framework named \texttt{RectifyFlow}. Specifically, by integrating Dual-View Plan Construction and Dependency-aware Plan Rectification, \texttt{RectifyFlow} improves edge-side execution reliability and enables precise, efficient selective plan updates, substantially reducing cloud API costs with minimal performance degradation. Extensive experiments on tool-use benchmarks demonstrate that \texttt{RectifyFlow} achieves a favorable quality--cost trade-off compared with existing approaches, retaining approximately 93\% of Cloud-only performance while reducing cloud API costs by about 56\% on average.

% \section*{LLM Usage Statement}
% Large language models were used during this project for manuscript language polishing, figure and layout drafting, and AI-assisted software engineering (``vibe coding'') of evaluation, data-processing, and visualization scripts. In addition, LLM and VLM inference APIs serve as core runtime components within the CUA-SEE synthesis pipeline and the evaluated computer-use agent rollouts, as detailed in Section~\ref{sec:method} and Appendix~\ref{sec:implementation}. All methodological designs, code implementations, experimental results, and scientific claims were inspected and verified by the authors, who take full responsibility for the contents of this paper.

{\small
\bibliographystyle{ieeenat_fullname}
\bibliography{main}
}

% \clearpage
\newpage
\setcounter{page}{1}
% \maketitlesupplementary
\appendix

\onecolumn

\section{Algorithm of \texttt{RectifyFlow}}

\begin{algorithm}[t]
\caption{Dependency-aware Plan Rectification (DPR)}
\label{alg:dpr}
% \centering
\resizebox{0.8\linewidth}{!}{%
\begin{minipage}{\linewidth}
\begin{algorithmic}[1]
\Require Cloud model $\mathcal M_{\mathrm C}$,
         context $\chi_\ell
         =(\Pi^{(\ell)},\mathcal B,h,\xi_\ell)$
\Ensure Revised plan $\Pi^{(\ell+1)}$
        and execution instruction $I_\ell$

\State $(\mathcal G^{(\ell)},\mathcal P^{(\ell)})
       \gets \Pi^{(\ell)}$
\State Identify interrupted node $p_r$ from $\xi_\ell$

\Statex \textit{Backward deviation localization}
\State Compare $\mathcal P^{(\ell)}$ with
       $\mathcal B$, $h$, and $\xi_\ell$
\State Trace predecessor paths of $p_r$
       in $\mathcal G^{(\ell)}$
\State $\mathcal M_{\mathrm C}$ identifies
       the earliest evidence-supported deviation source $p_s$
\If{$p_s$ is a missing prerequisite}
    \State Add $p_s$ and its dependencies
           to $\mathcal G^{(\ell)}$
\EndIf

\Statex \textit{Forward impact analysis}
\State $\mathcal R_\ell \gets
       \{p_j \in V(\mathcal G^{(\ell)})
       \mid p_s \leadsto^{*} p_j\}$

\Statex \textit{Selective plan rectification}
\State $\delta_\ell \gets
       \mathcal M_{\mathrm C}(\chi_\ell,\mathcal R_\ell)$
\Statex \hspace{\algorithmicindent}
       $\delta_\ell =
       (\delta_\ell^{\mathrm{plan}},
        \delta_\ell^{\mathrm{state}})$
\State $\delta_\ell^{\mathrm{plan}}$ specifies
       necessary edits within $\mathcal R_\ell$
\State $\delta_\ell^{\mathrm{state}}$ specifies
       recovery nodes for side effects recorded in $h$
\State Apply $\delta_\ell$ to obtain
       $\Pi^{(\ell+1)}$, preserving unaffected components
\State Update dependency relations, execution order,
       and node specifications consistently
\State Generate $I_\ell$: starting node,
       preserved completed nodes, and nodes to re-execute
\State \Return $\Pi^{(\ell+1)},I_\ell$
\end{algorithmic}
\end{minipage}%
}
\end{algorithm}

\begin{algorithm}[t!]
\caption{\texttt{RectifyFlow}}
\label{alg:RectifyFlow}
% \centering
\resizebox{0.8\linewidth}{!}{%
\begin{minipage}{\linewidth}
\begin{algorithmic}[1]
\Require Task $q$, tools $\mathcal T$,
         models $\mathcal M_{\mathrm C},\mathcal M_{\mathrm E}$,
         local repair budget $K$
\Ensure Task result or termination status for $q$

\State $\ell \gets 0$; $r \gets 1$
\State $\mathcal B \gets \varnothing$; $h \gets \varnothing$

\Statex \textit{Cloud: dual-view plan construction}
\State $\mathcal M_{\mathrm C}$ selects
       $\mathcal U \subseteq \mathcal T$
       and constructs $\mathcal G^{(0)}$ for $q$
\State $\mathcal M_{\mathrm C}$ selects a topological order
       $\mathcal P^{(0)}$ of $\mathcal G^{(0)}$
\For{each node $p$ in $\mathcal P^{(0)}$}
    \State $\mathcal M_{\mathrm C}$ encodes upstream
           output references and generates $\theta_p,\phi_p$
    \State $p \gets (d_p,u_p,\theta_p,\phi_p)$
\EndFor
\State $\Pi^{(0)}
       \gets (\mathcal G^{(0)},\mathcal P^{(0)})$
\State Send $\Pi^{(0)}$ to $\mathcal M_{\mathrm E}$

\Statex \textit{Edge: sequential execution and local recovery}
\While{$r \leq |\mathcal P^{(\ell)}|$
       \textbf{and} execution has not terminated}
    \State $p \gets \mathcal P^{(\ell)}[r]$
    \If{$p$ has a retained valid completed result}
        \State $r \gets r+1$; \textbf{continue}
    \EndIf

    \State $\mathcal M_{\mathrm E}$ evaluates
           $\phi_p$ using $\mathcal B$
    \If{$\phi_p$ evaluates to false}
        \State Record $p$ as skipped in $h$
        \State $r \gets r+1$; \textbf{continue}
    \EndIf

    \State Mark $p$ as incomplete; $k \gets 0$
    \If{$\phi_p$ is empty or true,
        and required bindings are available}
        \State $\mathbf a \gets
               \mathcal M_{\mathrm E}
               (d_p,u_p,\theta_p,\mathcal B)$
        \State Invoke $u_p(\mathbf a)$;
               record the call and feedback in $h$
    \Else
        \State Record the unmet requirements in $h$
    \EndIf

    \While{$p$ is incomplete \textbf{and} $k<K$
           \textbf{and} feedback indicates a repairable argument error}
        \State $\mathcal M_{\mathrm E}$ revises $\mathbf a$
               using $\theta_p$, the tool specification, and feedback
        \State Invoke $u_p(\mathbf a)$;
               record the retry and feedback in $h$
        \State $k \gets k+1$
    \EndWhile

    \If{$p$ completes successfully}
        \State Bind its output fields in $\mathcal B$
        \State Record completion in $h$; $r \gets r+1$
    \Else
        \State Form $\xi_\ell$ from $p$,
               unmet requirements, and recovery feedback
        \State $\chi_\ell
               \gets (\Pi^{(\ell)},\mathcal B,h,\xi_\ell)$
        \State Send $\chi_\ell$ to $\mathcal M_{\mathrm C}$

        \Statex \textit{Cloud: dependency-aware rectification}
        \State $(\Pi^{(\ell+1)},I_\ell)
               \gets \Call{DPR}{\mathcal M_{\mathrm C},\chi_\ell}$
        \State Send $(\Pi^{(\ell+1)},I_\ell)$
               to $\mathcal M_{\mathrm E}$

        \Statex \textit{Edge: resume the revised plan}
        \State Adopt $\Pi^{(\ell+1)}$ and apply $I_\ell$
        \State Retain valid results and discard invalidated bindings
        \State Mark nodes requiring re-execution according to $I_\ell$
        \State $r \gets$ the starting position specified by $I_\ell$
        \State $\ell \gets \ell+1$
    \EndIf
\EndWhile

\State \Return Task result or termination status
       for $q$, based on $\mathcal B$ and $h$
\end{algorithmic}
\end{minipage}%
}
\end{algorithm}

Algorithm~\ref{alg:RectifyFlow} illustrates the overall workflow of \texttt{RectifyFlow}. Given a task $q$, the cloud model $\mathcal M_{\mathrm C}$ first constructs an initial dual-view plan $\Pi^{(0)}=(\mathcal G^{(0)},\mathcal P^{(0)})$, where the dependency view captures tool dependencies and the execution view provides an ordered sequence of executable nodes with node-level guidance. Each node is augmented with output references, argument-grounding specifications, and execution criteria, and is then executed sequentially by the edge model $\mathcal M_{\mathrm E}$. During execution, $\mathcal M_{\mathrm E}$ maintains the binding map $\mathcal B$ and interaction history $h$, which record generated outputs, execution progress, tool feedback, and environment changes. For each node, the edge model evaluates its execution criterion, constructs tool arguments according to the provided guidance, and performs local recovery within a limited budget for recoverable failures. When execution cannot proceed, \texttt{RectifyFlow} collects the execution evidence $\chi_\ell=(\Pi^{(\ell)},\mathcal B,h,\xi_\ell)$ and invokes the cloud model for dependency-aware rectification, as detailed in Algorithm~\ref{alg:dpr}. The rectification process first identifies the deviation source by tracing backward over the dependency view, then analyzes downstream impact to determine the candidate scope, and finally generates a selective rectification patch that combines necessary plan updates and state-consistency recovery operations. The revised dual-view plan $\Pi^{(\ell+1)}$ and execution instruction are sent back to the edge model, which preserves valid results, applies required updates, and resumes execution from the specified point. This iterative process continues until the task is completed or termination is reached.

\section{Details of the experimental setup}
\label{sec:appendix_dataset_baseline}
\subsection{Dataset Details.}

\para{ToolSandbox~\citep{lu2025toolsandbox}.}
ToolSandbox is a benchmark for evaluating stateful and multi-turn tool-use agents, where agents interact with external tools under evolving task states. Following the official evaluation protocol, we report the similarity score, which measures the alignment between agent execution trajectories and target milestones. ToolSandbox evaluates tool-use capability from two perspectives: scenario complexity and tool robustness. The scenario-based evaluation contains seven categories: Single Tool Call (STC) and Multiple Tool Call (MTC) measure tool invocation complexity; Single User Turn (SUT) and Multiple User Turn (MUT) evaluate interaction length; State Dependency (SD) tests execution under evolving states; Canonicalization (C) assesses input/output normalization; and Insufficient Information (II) evaluates the ability to identify missing information and request necessary clarification. For robustness evaluation, ToolSandbox introduces controlled tool perturbations. The distraction tool settings (0 DT, 3 DT, and 10 DT) vary the number of irrelevant tools to increase selection difficulty, while Tool Name Scrambling (TNS), Tool Description Scrambling (TDS), Argument Description Scrambling (ADS), and Argument Type Scrambling (ATS) evaluate robustness to ambiguous tool semantics and inconsistent tool specifications.

\para{BFCL-V4~\citep{patil2025berkeley}.}
BFCL-V4 is a benchmark for evaluating function-calling capability under realistic multi-turn scenarios. We use the official task success rate as the evaluation metric. The multi-turn test subset consists of four categories: Base, which contains standard function-calling tasks without additional perturbations; Long Context, which evaluates tasks with extended contextual information; Missing Functions, where relevant functions are unavailable and agents must handle incomplete tool specifications; and Missing Parameters, where agents are required to identify and recover missing function arguments.

\subsection{Baseline Details.}
We compare \texttt{RectifyFlow} with representative edge--cloud collaboration approaches and reference systems. Cloud-only uses the cloud LLM to perform all reasoning and tool-use decisions, providing an upper-bound performance reference without edge-side cost reduction. Local-only relies solely on the edge-side small model to complete planning and tool execution, representing the low-cost but capability-limited setting.

MiniCPM5-2B~\citep{minicpm4} is a lightweight model optimized for edge-side agent scenarios, which is included as an additional local-model baseline to evaluate the impact of different SM capabilities. GAPG~\citep{fang2025bridging} reduces cloud inference cost by learning a model selection policy that determines whether each execution step should be handled by the edge model or the cloud model. AIMS~\citep{liu2026aims} performs adaptive model selection during agent execution by routing requests between edge and cloud models according to estimated execution requirements. Hera~\citep{zhang2026hera} introduces an edge--cloud collaborative execution strategy that dynamically assigns computation between local and cloud models to balance performance and inference cost. Minions~\citep{narayan2025cost} decomposes agent tasks into smaller units and allocates selected subtasks to local models to reduce cloud dependency. DoT~\citep{shao2025division} adopts a planning-based approach that generates intermediate execution structures and assigns tool-use operations between edge and cloud models. HybridFlow~\citep{dong2025hybridflow} performs hybrid execution by combining cloud reasoning and edge-side execution through task decomposition and execution allocation. Plan-and-Act~\citep{pmlr-v267-erdogan25a} decomposes tool-use tasks into planning and execution stages, where the LLM iteratively generates plans and selects actions based on execution feedback. ReWOO~\citep{xu2023rewoo} separates reasoning from tool execution by generating a tool-use plan in advance and reducing intermediate LLM calls through deferred execution.

For baselines that require training, we use the category-wise randomly sampled training split to train their method-specific edge--cloud allocation components. All baselines are reproduced by following their official open-source implementations or the procedures described in the original papers as closely as possible. We use consistent dataset splits and evaluation protocols across methods to ensure a fair and accurate comparison.
\section{Details of the experimental results}
\begin{table*}[t]
    \centering
    \caption{Performance across ToolSandbox scenario categories and average cloud API cost.}
    \label{tab:toolsandbox_scenarios}
    \small
    \setlength{\tabcolsep}{4pt}
    \renewcommand{\arraystretch}{1.15}
    \resizebox{0.88\textwidth}{!}{%
    \begin{tabular}{@{}c*{10}{c}@{}}
        \toprule
        \multicolumn{11}{c}{\textbf{ToolSandbox}} \\
        \midrule

        \multirow{2}{*}{\textbf{Method}}
        & \multicolumn{8}{c}{\textbf{Performance} ($\times 10^{-2}$)$\uparrow$}
        & \multirow{2}{*}{\shortstack{\textbf{API Cost}$\downarrow$\\($\times 10^{-3}$ \$)}}
        & \multirow{2}{*}{\shortstack{\textbf{Relative to Cloud-only}\\Perf.$\uparrow$ / Cost$\downarrow$}} \\

        \cmidrule(lr){2-9}
        & STC & MTC & SUT & MUT & SD & C & II & Avg.
        & & \\
        \midrule

        Cloud-only
        & 95.01 & 76.48 & 85.58 & 63.51 & 81.75 & 73.18 & 19.04
        & 70.65 & 2.173 & 100.00\% / 100.00\% \\

        Local-only (Qwen3-8B)
        & 70.67 & 19.86 & 33.95 & 16.27 & 33.38 & 14.77 & 78.94
        & 38.26 & 0.000 & 54.16\% / 0.00\% \\

        MiniCPM5-2B
        & 57.86 & 22.10 & 31.72 & 20.42 & 43.83 & 16.42 & 75.03
        & 38.20 & 0.000 & 54.07\% / 0.00\% \\

        GAPG
        & 94.74 & 53.84 & 67.34 & 44.59 & 81.83 & 40.27 & 37.03
        & 59.95 & 1.469 & 84.85\% / 67.59\% \\

        AIMS
        & 80.11 & 41.84 & 52.31 & 39.51 & 74.45 & 29.41 & 59.70
        & 53.90 & 0.914 & 76.30\% / 42.06\% \\

        Hera
        & 82.38 & 54.32 & 65.12 & 43.43 & 79.96 & 42.57 & 43.67
        & 58.78 & 1.550 & 83.20\% / 71.35\% \\

        DoT
        & 93.47 & 70.51 & 79.13 & 62.24 & 78.64 & 66.15 & 16.78
        & 66.70 & 1.962 & 94.41\% / 90.28\% \\

        Minions
        & 65.56 & 33.39 & 40.01 & 37.90 & 41.90 & 28.58 & 64.78
        & 44.59 & 1.438 & 63.11\% / 66.15\% \\

        HybridFlow
        & 87.14 & 40.39 & 51.96 & 41.18 & 59.77 & 31.83 & 78.66
        & 55.85 & 1.194 & 79.05\% / 54.94\% \\

        \midrule
        \textbf{\texttt{RectifyFlow}}
        & 92.48 & 65.33 & 76.47 & 52.78 & 72.36 & 58.74 & 35.67
        & \textbf{64.83} & \textbf{1.057}
        & \textbf{91.77\% / 48.66\%} \\

        \bottomrule
    \end{tabular}%
    }

\end{table*}

\begin{table*}[t]
    \centering
    \caption{Performance across ToolSandbox tool augmentations and average cloud API cost.}
    \label{tab:toolsandbox_augmentations}
    \small
    \setlength{\tabcolsep}{4pt}
    \renewcommand{\arraystretch}{1.15}
    \resizebox{0.88\textwidth}{!}{%
    \begin{tabular}{@{}c*{10}{c}@{}}
        \toprule
        \multicolumn{11}{c}{\textbf{ToolSandbox}} \\
        \midrule

        \multirow{2}{*}{\textbf{Method}}
        & \multicolumn{8}{c}{\textbf{Performance} ($\times 10^{-2}$)$\uparrow$}
        & \multirow{2}{*}{\shortstack{\textbf{API Cost}$\downarrow$\\($\times 10^{-3}$ \$)}}
        & \multirow{2}{*}{\shortstack{\textbf{Relative to Cloud-only}\\Perf.$\uparrow$ / Cost$\downarrow$}} \\

        \cmidrule(lr){2-9}
        & 0 DT & 3 DT & 10 DT & TNS & TDS & ADS & ATS & Avg.
        & & \\
        \midrule

        Cloud-only
        & 70.96 & 66.44 & 68.84 & 59.16 & 68.29 & 67.17 & 71.77
        & 67.52 & 2.173 & 100.00\% / 100.00\% \\

        Local-only (Qwen3-8B)
        & 39.15 & 40.87 & 27.66 & 46.47 & 33.49 & 43.12 & 37.66
        & 38.35 & 0.000 & 56.79\% / 0.00\% \\

        MiniCPM5-2B
        & 38.57 & 39.39 & 56.50 & 41.80 & 34.35 & 38.46 & 33.94
        & 40.43 & 0.000 & 59.88\% / 0.00\% \\

        GAPG
        & 64.98 & 50.99 & 56.28 & 51.17 & 57.04 & 55.92 & 57.79
        & 56.31 & 1.469 & 83.40\% / 67.59\% \\

        AIMS
        & 56.80 & 52.28 & 59.08 & 45.54 & 51.03 & 51.82 & 47.04
        & 51.94 & 0.914 & 76.93\% / 42.06\% \\

        Hera
        & 60.32 & 61.20 & 48.90 & 55.42 & 54.19 & 49.46 & 59.12
        & 55.52 & 1.550 & 82.22\% / 71.35\% \\

        DoT
        & 67.07 & 62.61 & 65.66 & 57.48 & 60.67 & 66.01 & 61.87
        & 63.05 & 1.962 & 93.39\% / 90.28\% \\

        Minions
        & 45.45 & 43.68 & 57.17 & 50.12 & 38.47 & 42.42 & 46.38
        & 46.24 & 1.438 & 68.49\% / 66.15\% \\

        HybridFlow
        & 53.97 & 55.21 & 52.58 & 56.34 & 51.20 & 57.99 & 58.34
        & 55.09 & 1.194 & 81.59\% / 54.94\% \\

        \midrule
        \textbf{\texttt{RectifyFlow}}
        & 69.59 & 63.21 & 52.09 & 57.93 & 62.82 & 62.62 & 64.99
        & \textbf{61.89} & \textbf{1.057}
        & \textbf{91.67\% / 48.66\%} \\

        \bottomrule
    \end{tabular}%
    }

\end{table*}

\begin{table*}[t]
    \centering
    \caption{Task performance on BFCL and average cloud API cost.}
    \label{tab:bfcl_multiturn}
    \small
    \setlength{\tabcolsep}{6pt}
    \renewcommand{\arraystretch}{1.15}
    \resizebox{0.88\textwidth}{!}{%
    \begin{tabular}{@{}c*{7}{c}@{}}
        \toprule
        \multicolumn{8}{c}{\textbf{BFCL}} \\
        \midrule

        \multirow{2}{*}{\textbf{Method}}
        & \multicolumn{5}{c}{\textbf{Performance} ($\times 10^{-2}$)$\uparrow$}
        & \multirow{2}{*}{\shortstack{\textbf{API Cost}$\downarrow$\\($\times 10^{-3}$ \$)}}
        & \multirow{2}{*}{\shortstack{\textbf{Relative to Cloud-only}\\Perf.$\uparrow$ / Cost$\downarrow$}} \\

        \cmidrule(lr){2-6}
        & Base
        & \shortstack{Long\\Context}
        & \shortstack{Missing\\Functions}
        & \shortstack{Missing\\Parameters}
        & Avg.
        & & \\
        \midrule

        Cloud-only
        & 91.88 & 75.62 & 76.88 & 80.00
        & 81.09 & 5.803 & 100.00\% / 100.00\% \\

        Local-only (Qwen3-8B)
        & 8.75 & 4.38 & 6.88 & 7.50
        & 6.88 & 0.000 & 8.48\% / 0.00\% \\

        MiniCPM5-2B
        & 5.00 & 3.75 & 4.38 & 4.38
        & 4.38 & 0.000 & 5.39\% / 0.00\% \\

        GAPG
        & 52.50 & 38.75 & 45.62 & 45.62
        & 45.63 & 2.809 & 56.26\% / 48.41\% \\

        AIMS
        & 46.88 & 22.50 & 36.88 & 41.88
        & 37.03 & 2.635 & 45.66\% / 45.41\% \\

        Minions
        & 50.00 & 48.12 & 45.62 & 50.00
        & 48.44 & 3.023 & 59.73\% / 52.10\% \\

        Hera
        & 43.75 & 31.25 & 36.88 & 36.25
        & 37.03 & 2.383 & 45.66\% / 41.06\% \\

        DoT
        & 18.12 & 16.88 & 13.12 & 18.75
        & 16.72 & 2.646 & 20.62\% / 45.60\% \\

        HybridFlow
        & 56.88 & 47.50 & 52.50 & 55.62
        & 53.13 & 2.337 & 65.51\% / 40.27\% \\

        \midrule
        \textbf{\texttt{RectifyFlow}}
        & 76.88 & 72.50 & 78.12 & 79.38
        & \textbf{76.72} & \textbf{2.286}
        & \textbf{94.61\% / 39.39\%} \\

        \bottomrule
    \end{tabular}%
    }
\end{table*}

\paragraph{Detailed Performance Analysis.}
To provide a more fine-grained analysis, we further report the performance of different methods across individual task categories in ToolSandbox and BFCL. These results complement the overall comparison in \S~\ref{sec-exp} by analyzing the robustness of each approach under different tool-use scenarios.

\subpara{ToolSandbox Scenario Analysis.}
Tab.~\ref{tab:toolsandbox_scenarios} presents the performance across different ToolSandbox scenario categories. \texttt{RectifyFlow} consistently achieves strong performance across diverse task types, including single-tool calling (STC), multi-tool calling (MTC), and single- and multi-turn user interactions (SUT/MUT). In particular, it achieves an average performance of 64.83 while requiring only $1.057\times10^{-3}$ USD/task, preserving 91.77\% of Cloud-only performance with less than half of its API cost. Compared with other collaboration methods, \texttt{RectifyFlow} provides a more balanced trade-off across different categories rather than relying on improvements from specific task types.

\subpara{Tool Augmentation Analysis.}
Tab.~\ref{tab:toolsandbox_augmentations} further evaluates robustness under different tool augmentation settings. As the number and complexity of tool dependencies increase, existing methods exhibit larger performance variations due to frequent routing decisions or insufficient local execution capability. In contrast, \texttt{RectifyFlow} maintains stable performance across different augmentation settings, achieving 61.89 average performance with reduced cloud cost. This indicates that dependency-aware planning and selective rectification effectively handle increasing execution complexity.

\subpara{BFCL Multi-turn Analysis.}
Tab.~\ref{tab:bfcl_multiturn} reports results on the BFCL multi-turn subset, which requires continuous interactions under tool execution. \texttt{RectifyFlow} achieves 76.72 average performance, approaching Cloud-only execution (81.09) while reducing API cost from $5.803\times10^{-3}$ to $2.286\times10^{-3}$ USD/task. It also maintains strong performance under challenging cases involving long context, missing functions, and missing parameters, demonstrating that dependency-aware execution guidance and targeted rectification can effectively mitigate execution deviations in multi-turn scenarios.

\begin{figure*}[t!]
    \centering
    \includegraphics[width=0.9\linewidth]{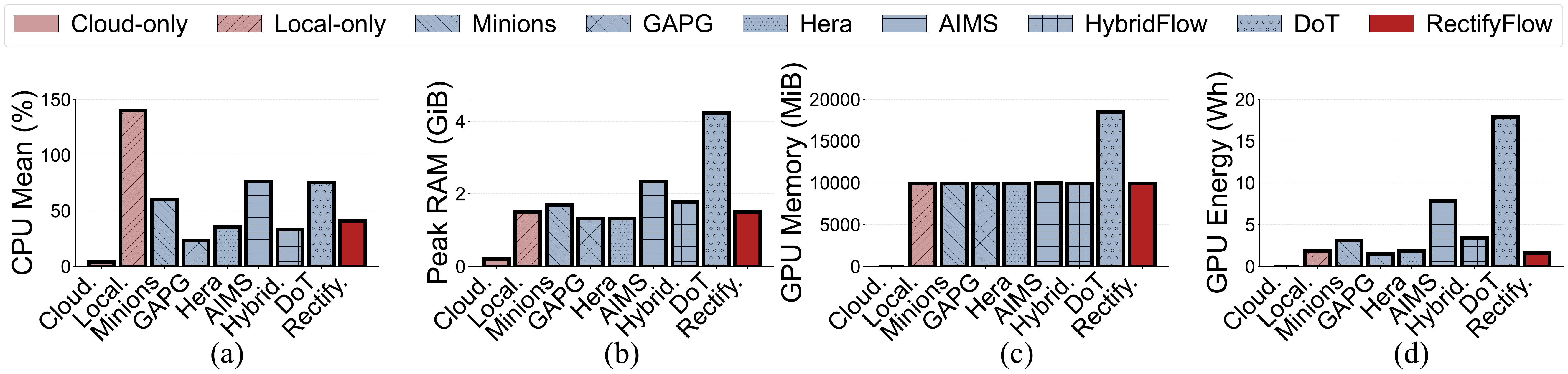}
    \caption{Comparison of Edge overhead across different methods.}
    \label{fig:Edge-cost}
\end{figure*}

\begin{figure*}[t!]
    \centering
    \includegraphics[width=0.9\linewidth]{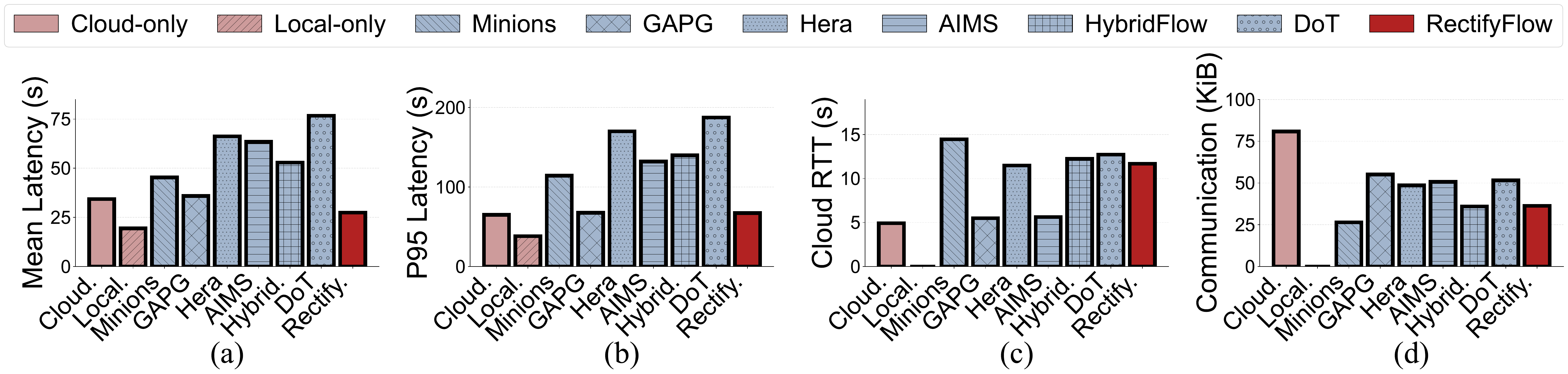}
    \caption{Comparison of latency and communication overhead across different methods with GPT–5.6–Terra.}
    \label{fig:gpt_runtime_overhead}
\end{figure*}

\begin{figure*}[t!]
    \centering
    \includegraphics[width=0.9\linewidth]{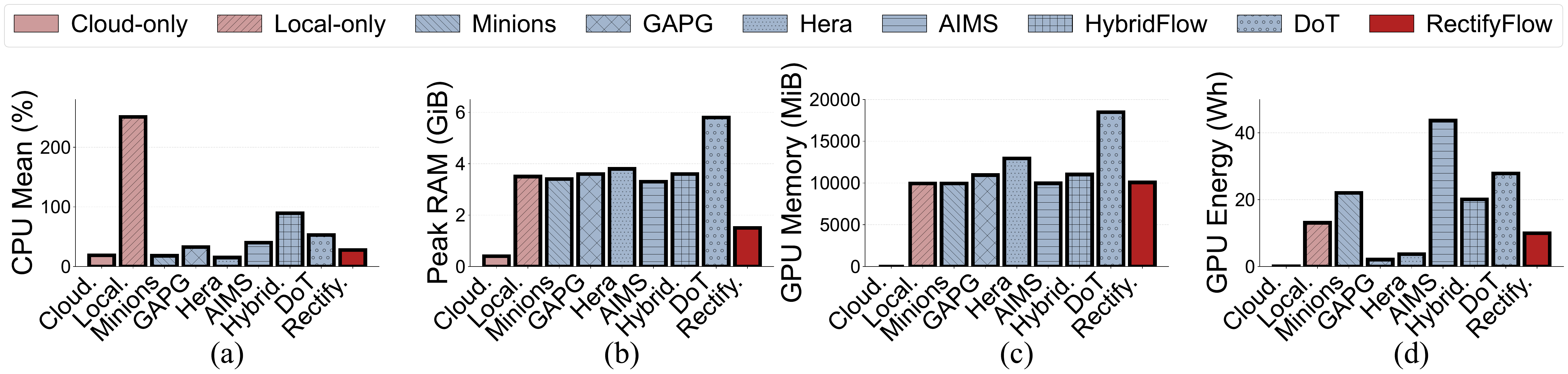}
    \caption{Comparison of Edge overhead across different methods with GPT–5.6–Terra.}
    \label{fig:gpt_edge_overhead}
    \vspace{-8pt}
\end{figure*}

\paragraph{Cache-aware API Cost.}\label{sec:cache_overhead}

We further evaluate cloud API costs by accounting for prompt caching. Specifically, we distinguish cache-hit and cache-miss input tokens and apply their corresponding API prices, together with output token prices, based on the token usage reported by the API. \textcolor{black}{As shown in Tab.~\ref{tab:cache_cost}, \texttt{RectifyFlow} achieves the lowest API cost among cloud-based methods, at only $0.446 \times 10^{-3}$ USD per task. This represents a 67.84\% reduction compared with Cloud-only and a 22.57\% reduction compared with the next most cost-efficient baseline, AIMS. These results demonstrate that \texttt{RectifyFlow} maintains its cost advantage even when cache discounts are explicitly considered.}

\begin{table*}[t]
    \centering
    \color{black}
    \caption{Cache-aware cloud API costs on ToolSandbox.}
    \label{tab:cache_cost}
    \large
    \setlength{\tabcolsep}{6pt}
    \resizebox{0.98\textwidth}{!}{%
    \begin{tabular}{@{}lccccccccc@{}}
        \toprule
        \textbf{Methods}
        & Cloud-only
        & Local-only
        & GAPG
        & AIMS
        & Minions
        & Hera
        & DoT
        & HybridFlow
        & \textbf{\texttt{RectifyFlow}} \\
        \midrule
        \textbf{API Cost} $\downarrow$ ($\times 10^{-3}$ USD/task)
        & 1.387
        & 0.000
        & 0.803
        & 0.576
        & 1.009
        & 0.930
        & 1.054
        & 0.836
        & \textbf{0.446} \\
        \bottomrule
    \end{tabular}%
    }
\end{table*}

\paragraph{Edge-side Resource Overhead.}\label{sec:edge_overhead}

We analyze the edge-side resource consumption under the default model configuration. Fig.~\ref{fig:Edge-cost} compares CPU utilization, memory consumption, GPU memory usage, and energy consumption across different methods. \texttt{RectifyFlow} introduces moderate edge-side overhead while enabling reliable local execution. It requires 40.94\% average CPU utilization and 1.50 GiB peak RAM, avoiding the high computation burden of Local-only execution and the additional coordination overhead of several collaborative methods. Its GPU memory consumption is 9.9 GiB, comparable to other edge-assisted approaches and substantially lower than DoT (18.5 GiB). Moreover, \texttt{RectifyFlow} consumes only 1.576 Wh GPU energy, reducing energy consumption by 49.1\%, 54.0\%, and 80.2\% compared with Minions, HybridFlow, and DoT, respectively. These results demonstrate that \texttt{RectifyFlow} achieves reliable tool execution without introducing excessive edge-side resource overhead.

\paragraph{Detailed Performance Metrics and System Overhead under GPT-5.6-Terra.}

\begin{table}[t]
    \centering
    \color{black}
    \caption{Average performance and cloud API cost on BFCL-V4 with GPT-5.6-Terra.}
    \label{tab:gpt_bfcl_results}
    \large
    \setlength{\tabcolsep}{6pt}
    \resizebox{0.5\linewidth}{!}{%
    \begin{tabular}{@{}cccc@{}}
        \toprule
        \textbf{Methods}
        & \shortstack{\textbf{Avg. Perf.}$\uparrow$\\($\times 10^{-2}$)}
        & \shortstack{\textbf{API Cost}$\downarrow$\\($\times 10^{-3}$ \$)}
        & \shortstack{\textbf{vs. Cloud-only}\\Perf.$\uparrow$ / Cost$\downarrow$} \\
        \midrule

        Cloud-only
        & 82.97 & 35.650 & 100.00\% / 100.00\% \\

        Local-only
        & 5.00 & 0.000 & 6.03\% / 0.00\% \\
        \midrule

        GAPG
        & 60.00 & 27.580 & 72.32\% / 77.36\% \\

        AIMS
        & 44.06 & 26.182 & 53.11\% / 73.44\% \\

        Hera
        & 54.06 & 27.120 & 65.16\% / 76.07\% \\

        DoT
        & 29.06 & 29.544 & 35.03\% / 82.87\% \\

        Minions
        & 39.06 & 25.275 & 47.08\% / 70.90\% \\

        HybridFlow
        & 55.94 & 30.558 & 67.42\% / 85.72\% \\

        \midrule
        \textbf{\texttt{RectifyFlow}}
        & \textbf{80.00} & \textbf{22.370}
        & \textbf{96.42\% / 62.75\%} \\

        \bottomrule
    \end{tabular}%
    }
    \vspace{-5pt}
\end{table}
\textcolor{black}{As shown in Tab.~\ref{tab:gpt_bfcl_results}, \texttt{RectifyFlow} achieves an average performance of 80.00, retaining 96.42\% of Cloud-only performance while reducing API costs by 37.25\%. It also incurs the lowest API cost among cloud-based methods, demonstrating a favorable performance–cost trade-off under GPT-5.6-Terra.}

To further evaluate the robustness of \texttt{RectifyFlow} under different cloud LLM configurations, we replace the default cloud model with GPT-5.6-Terra while keeping the edge model and framework unchanged. Fig.~\ref{fig:gpt_runtime_overhead} presents the corresponding latency and communication overhead. \texttt{RectifyFlow} achieves 27.4s average latency and 67.1s P95 latency, which remain lower than most collaborative baselines that require frequent cloud interactions. The average cloud RTT is 11.68s, and the communication overhead is 36.31 KiB/task, indicating that the plan-guided execution strategy continues to reduce unnecessary cloud exchanges under different cloud models. Fig.~\ref{fig:gpt_edge_overhead} further reports the edge-side resource consumption with GPT-5.6-Terra. \texttt{RectifyFlow} maintains a similar resource profile, requiring only 27.6\% CPU utilization, 1.5 GiB peak RAM, and 10.07 GiB GPU memory. Its GPU energy consumption is 9.929 Wh, remaining lower than most collaborative baselines. These results confirm that the efficiency advantages of \texttt{RectifyFlow} are not tied to a specific cloud model and remain stable across different cloud LLM configurations.

% Required packages:
% \usepackage{booktabs}
% \usepackage{adjustbox}
% \usepackage{pifont}

% Add these definitions once in the preamble.
\newcommand{\ablon}{\ding{51}}
\newcommand{\abloff}{\ding{55}}

\begin{table*}[t]
    \centering
    \caption{
        Fine-grained component ablation of \texttt{RectifyFlow}
        on ToolSandbox.
        \ablon{} and \abloff{} indicate enabled and disabled components,
        respectively.
    }
    \label{tab:component_ablation}

    \small
    \setlength{\tabcolsep}{4pt}
    \renewcommand{\arraystretch}{1.18}

    \begin{adjustbox}{max width=0.9\textwidth}
    \begin{tabular}{@{}lccccccccc@{}}
        \toprule

        \textbf{Variant}
        & \multicolumn{3}{c}{\textbf{DPC}}
        & \multicolumn{3}{c}{\textbf{DPR}}
        & \multicolumn{3}{c}{\textbf{Evaluation}} \\

        \cmidrule(lr){2-4}
        \cmidrule(lr){5-7}
        \cmidrule(l){8-10}

        & \shortstack{Output\\References}
        & \shortstack{Argument\\Grounding}
        & \shortstack{Execution\\Criteria}
        & \shortstack{Backward\\Localization}
        & \shortstack{Forward\\Impact Analysis}
        & \shortstack{Selective\\Patch}
        & \shortstack{Avg. Perf.$\uparrow$\\($\times 10^{-2}$)}
        & \shortstack{API Cost$\downarrow$\\
                      ($10^{-3}$ \$)}
        & \shortstack{Cloud Calls$\downarrow$\\
                      (per task)} \\

        \midrule

        \texttt{RectifyFlow}
        & \ablon & \ablon & \ablon
        & \ablon & \ablon & \ablon
        & 64.83 & 1.057 & 1.39 \\

        \midrule
        \multicolumn{10}{@{}l}{
            \textit{A. Ablating DPC}
        } \\[2pt]

        w/o output references
        & \abloff & \ablon & \ablon
        & \ablon & \ablon & \ablon
        & 58.32 & 1.889 & 1.98 \\

        w/o argument grounding
        & \ablon & \abloff & \ablon
        & \ablon & \ablon & \ablon
        & 56.61 & 1.694 & 2.13 \\

        w/o execution criteria
        & \ablon & \ablon & \abloff
        & \ablon & \ablon & \ablon
        & 61.68 & 1.153 & 1.54 \\

        w/o DPC
        & \abloff & \abloff & \abloff
        & \ablon & \ablon & \ablon
        & 50.60  & 2.052 & 2.60 \\
        \midrule
        \multicolumn{10}{@{}l}{
            \textit{B. Ablating DPR}
        } \\[2pt]

        w/o backward localization
        & \ablon & \ablon & \ablon
        & \abloff & \ablon & \ablon
        & 59.28 & 1.174 & 1.53 \\

        w/o forward impact analysis
        & \ablon & \ablon & \ablon
        & \ablon & \abloff & \ablon
        & 62.17 & 1.094 & 1.40 \\

        w/o selective plan rectification
        & \ablon & \ablon & \ablon
        & \ablon & \ablon & \abloff
        & 63.26 & 1.217 & 1.42 \\

        w/o $\mathcal{G}$
        & \ablon & \ablon & \ablon
        & \abloff & \abloff & \ablon
        & 61.83 & 1.262 & 1.59 \\

        w/o DPR
        & \ablon & \ablon & \ablon
        & \abloff & \abloff & \abloff
        & 61.93 & 1.254 & 1.63 \\
        \bottomrule
    \end{tabular}
    \end{adjustbox}
\end{table*}
\paragraph{Ablation Implementation.}\label{sec-Ablation}  To provide a more fine-grained understanding of each component, we conduct a detailed ablation study by individually removing the key components of DPC and DPR. For DPC ablations, the removed components are excluded from the execution view, requiring the edge SM to resolve the missing information from available observations. For DPR ablations, removed mechanisms are replaced with simplified recovery strategies: the interrupted node is treated as the deviation source without backward localization, the entire plan is considered as the candidate scope without impact analysis, all candidate nodes are modified without selective rectification, and the dependency graph is removed during graph-free recovery.

Tab.~\ref{tab:component_ablation} evaluates the contributions of DPC and DPR. The complete framework achieves the highest performance (64.83\%) with the lowest API cost ($1.057\times10^{-3}$ USD/task) and cloud invocation count (1.39), demonstrating the effectiveness of combining structured execution guidance with dependency-aware rectification. For DPC, removing the complete guidance mechanism decreases performance to 50.60\% and increases API cost to $2.052\times10^{-3}$ USD/task, confirming that execution guidance substantially reduces the reasoning burden on the edge SM. Among individual components, output references and argument grounding have the largest impact, indicating the importance of explicit dependency binding and tool-argument construction. For DPR, removing backward localization causes the largest performance drop (64.83\% to 59.28\%), showing that accurately identifying deviation sources is critical for effective recovery. Forward impact analysis further improves recovery quality by reconsidering affected downstream nodes. Removing selective rectification increases API cost from $1.057$ to $1.217\times10^{-3}$ USD/task, demonstrating that minimal updates reduce rectification overhead while preserving execution progress. Finally, removing dependency information results in lower performance (61.83\%) and higher cost ($1.262\times10^{-3}$ USD/task), indicating that dependency-aware analysis is essential beyond selective patching alone.
\begin{table}[t]
    \centering
    \caption{Analysis of plan accuracy and the effectiveness of plan rectifications.}
    \label{tab:plan_structural_metrics}
    \small

    \begin{adjustbox}{max width=0.6\linewidth}
    \setlength{\tabcolsep}{5pt}
    \renewcommand{\arraystretch}{1.15}
    \begin{tabular}{@{}lcccc@{}}
        \toprule
        \multirow{2}{*}{\textbf{Stage}}
        & \multicolumn{2}{c}{\textbf{Sequence Similarity}}
        & \multirow{2}{*}{\shortstack{\textbf{Mean LCS}\\\textbf{Recall}}}
        & \multirow{2}{*}{\shortstack{\textbf{Mean Tool}\\\textbf{Recall}}} \\
        \cmidrule(lr){2-3}
        & \textbf{Mean} & \textbf{Median} & & \\
        \midrule
        Initial plan ($P_0$)
        & 91.18 & 92.31 & 90.97 & 91.83 \\

        First-patch stage ($P_1$)
        & 92.69 & 94.74 & 94.37 & 95.26 \\

        Second-patch stage ($P_2$)
        & 93.50 & 100.00 & 95.99 & 96.94 \\
        \bottomrule
    \end{tabular}
    \end{adjustbox}
    \vspace{-10pt}
\end{table}

\paragraph{Plan Quality and Rectification Effectiveness.}\label{sec-PlanQuality} Tab.~\ref{tab:plan_structural_metrics} analyzes the structural quality of generated plans and subsequent rectifications by comparing them with the corresponding ground-truth on the BFCL test set. The Initial stage is evaluated over all test instances, whereas the First-patch stage includes only instances that undergo at least one rectification, and the Second-patch stage further focuses on those requiring at least two rectifications. The initial plans already achieve high structural alignment, with 91.18\% sequence similarity, 90.97\% LCS recall, and 91.83\% tool recall, indicating that the dual-view plan construction provides reliable initial execution guidance for edge-side SMs. For instances requiring rectification, the First-patch stage achieves 92.69\% sequence similarity, 94.37\% LCS recall, and 95.26\% tool recall. Among instances undergoing at least two rectifications, the Second-patch stage further reaches 93.50\%, 95.99\%, and 96.94\% on these metrics, respectively. These results show that \texttt{RectifyFlow} produces structurally reliable initial plans and that its dependency-aware rectification can progressively improve plan consistency without frequent full replanning.

\begin{wrapfigure}{r}{0.28\columnwidth}
    \vspace{-8pt}
    \centering
    \includegraphics[width=\linewidth]{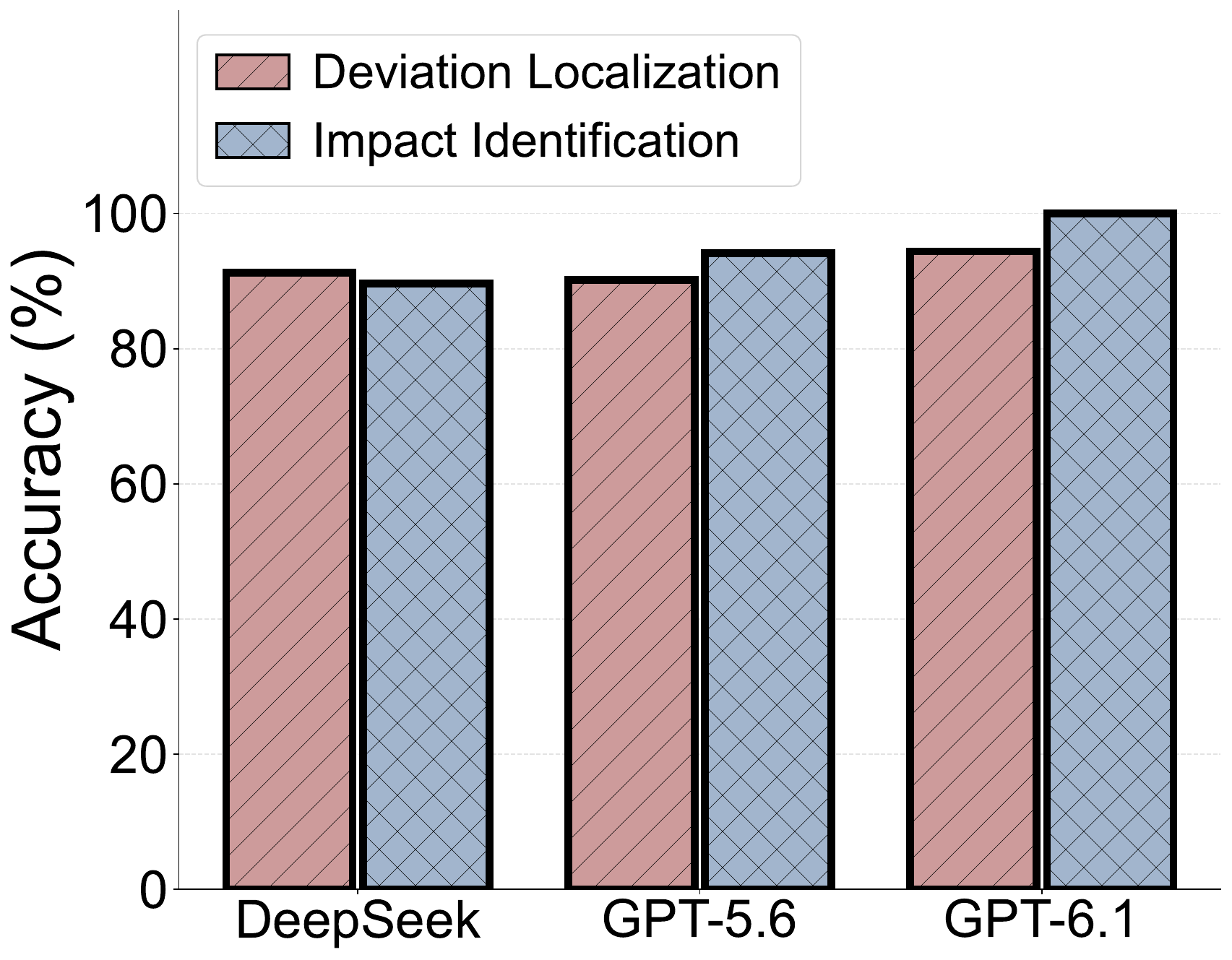}
    \caption{\textcolor{black}{Accuracy of backward deviation localization and forward impact analysis.}}
    \label{fig:deviation_localization_impact}
    \vspace{-20pt}
\end{wrapfigure}
\paragraph{Mechanism Validation.} \textcolor{black}{We evaluate the reliability of \texttt{RectifyFlow}'s deviation analysis across cloud models and characterize its cloud-side rectification process by examining the number of rectification rounds.}

\begin{wrapfigure}{r}{0.27\columnwidth}
    \vspace{-15pt}
    \centering
    \includegraphics[width=\linewidth]{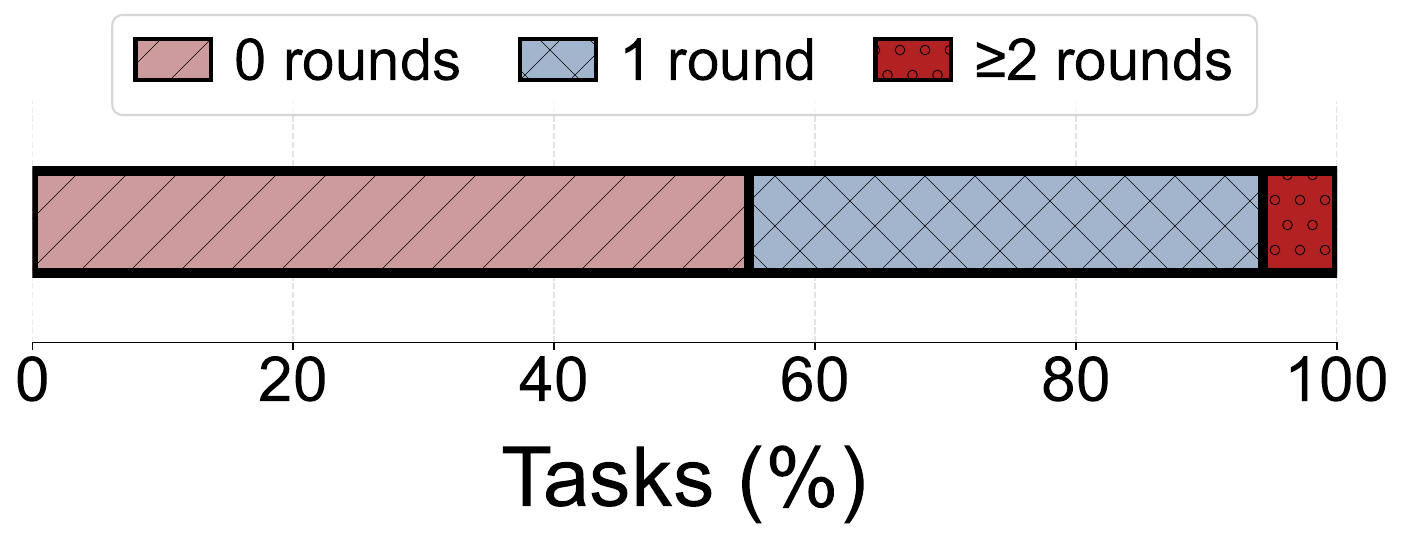}
    \caption{\textcolor{black}{Distribution of Cloud Rectification Rounds.}}
    \label{fig:cloud_repair_rounds}
    \vspace{-10pt}
\end{wrapfigure}
\subparagraph{Deviation Localization and Impact Identification.}
\textcolor{black}{To evaluate the reliability and generalizability of deviation localization and downstream impact analysis, we select ToolSandbox interaction trajectories in which \texttt{RectifyFlow} performs selective rectification. For each trajectory, we compare the deviation source identified through backward tracing with the ground-truth erroneous step, and evaluate forward impact analysis by comparing the identified downstream impact set with the corresponding reachable nodes in the dependency graph. As shown in Fig.~\ref{fig:deviation_localization_impact}, backward deviation localization achieves 90.17\%--94.43\% accuracy, while downstream impact identification reaches 89.66\%--100\% across the evaluated cloud models. These results demonstrate the reliability of both analyses and their generalizability across different cloud models.}

\subparagraph{Rectification Round Distribution.}
\textcolor{black}{We further examine the distribution of cloud Rectification rounds across ToolSandbox tasks to better understand how frequently execution deviations require repeated cloud-side intervention. As shown in Fig.~\ref{fig:cloud_repair_rounds}, 54.93\% of tasks require no cloud repair, suggesting that they can be completed without additional cloud-side correction. Another 39.41\% require only one repair round, while just 5.66\% involve two or more rounds. Notably, among tasks that require cloud repair, the vast majority are resolved within a single round. Overall, 94.34\% of tasks are completed with at most one cloud repair round, indicating that \texttt{RectifyFlow} can generally handle execution deviations without requiring repeated cloud-side intervention. This distribution also suggests that multi-round repairs are relatively uncommon, helping limit the frequency of additional cloud-side interactions.}

\paragraph{Prompt Design.}\label{sec-prompt} To instantiate \texttt{RectifyFlow}, we design four role-specific prompts for dual-view plan construction, edge execution, dependency-aware rectification, and final response generation. All prompts enforce structured JSON outputs to facilitate reliable interaction between model decisions and the execution engine. The cloud planning prompt guides $\mathcal M_{\mathrm C}$ to construct the dual-view plan by selecting relevant tools, building the dependency DAG, deriving the execution order, and annotating nodes with output references, argument-grounding specifications, and execution criteria. The edge execution prompt guides $\mathcal M_{\mathrm E}$ to execute nodes according to the execution view, instantiate tool arguments, evaluate execution conditions, and perform bounded local recovery for tool-supported errors. The rectification prompt guides $\mathcal M_{\mathrm C}$ to identify deviation sources through dependency analysis, determine affected nodes, and generate selective plan updates with state-consistency recovery when necessary. The complete prompts are provided below.
\begin{tcolorbox}[
    title={Cloud Prompt: Dual-View Plan Construction},
    colback=white,
    colbacktitle=white,
    colframe=black!55,
    coltitle=black,
    fonttitle=\bfseries\small,
    fontupper=\footnotesize,
    boxrule=0.5pt,
    arc=1mm,
    left=6pt,right=6pt,top=5pt,bottom=5pt
]
\raggedright
You are the cloud planner in \texttt{RectifyFlow}. Return JSON only.

\smallskip
Given the task and available tool schemas, construct a
dual-view plan.

\smallskip
1. Select task-relevant tools and define the required
operations. Assign each operation a stable node ID,
a semantic objective, and one selected tool.

\smallskip
2. Construct a dependency DAG with explicit data, state,
and control dependencies. Select a topological execution
order containing every node exactly once.

\smallskip
3. For each executable node, specify its objective,
selected tool, argument-grounding specification, and
execution criterion. The grounding specification must
identify argument names, sources, formats, and necessary
transformations. Use a null criterion for unconditional
nodes.

\smallskip
4. Represent unavailable upstream outputs with symbolic
references to their producer nodes and output fields.
Do not invent their values during planning.

\smallskip
5. Keep dependency edges, output references, and execution
order consistent. Execution criteria determine branch
applicability, not post-call success.

\smallskip
Use only available tools and supported task information.
Do not invent identifiers, states, or tool outputs.

\smallskip
\textbf{Input:}
User task; initial context; available tool schemas.

\smallskip
\textbf{Output:}
A JSON object containing
\texttt{dependency\_view} (nodes and typed edges) and
\texttt{execution\_view} (annotated nodes and execution order).
\end{tcolorbox}
\begin{tcolorbox}[
    title={Edge Prompt: Node Execution and Local Recovery},
    colback=white,
    colbacktitle=white,
    colframe=black!55,
    coltitle=black,
    fonttitle=\bfseries\small,
    fontupper=\footnotesize,
    boxrule=0.5pt,
    arc=1mm,
    left=6pt,right=6pt,top=5pt,bottom=5pt
]
\raggedright
You are the edge execution model in \texttt{RectifyFlow}.
Return JSON only.

\smallskip
Realize the current node using its execution specifications
and the supplied runtime evidence.

\smallskip
1. Evaluate the execution criterion using relevant bindings.
A null criterion is unconditional. Skip the node only
when its condition is false.

\smallskip
2. If information required to evaluate the criterion or
construct arguments is missing, report an interruption.
Do not interpret missing information as a false condition.

\smallskip
3. For an applicable node, instantiate concrete arguments
according to its argument-grounding specification.
Use exact tool argument names and supported values.

\smallskip
4. After a failed call, correct only argument errors
supported by the tool schema and observed feedback,
including formatting, type, enum, or computation errors.
Preserve the node objective, selected tool, and plan.

\smallskip
5. Return \texttt{plan\_defect} if the evidence reveals
a missing or incorrect operation or state prerequisite.
Return \texttt{cannot\_repair} if no supported local
correction is available.

\smallskip
Do not add tools, modify dependencies, guess missing
values, or alter user-provided facts.

\smallskip
\textbf{Input:}
Task; current node; current tool schema; relevant bindings;
runtime observations; previous failure and local attempts,
if any.

\smallskip
\textbf{Output:}
A JSON object with \texttt{decision}
(\texttt{execute}, \texttt{skip}, \texttt{plan\_defect},
or \texttt{cannot\_repair}), \texttt{arguments},
and a brief evidence-based \texttt{reason}.
\end{tcolorbox}

\begin{tcolorbox}[
    title={Cloud Prompt: Dependency-aware Plan Rectification},
    colback=white,
    colbacktitle=white,
    colframe=black!55,
    coltitle=black,
    fonttitle=\bfseries\small,
    fontupper=\footnotesize,
    boxrule=0.5pt,
    arc=1mm,
    left=6pt,right=6pt,top=5pt,bottom=5pt
]
\raggedright
You are the cloud rectification model in \texttt{RectifyFlow}.
Return JSON only.

\smallskip
Revise the current dual-view plan using execution evidence.
Preserve unaffected operations and valid completed results.

\smallskip
\textbf{Backward deviation localization.}

1. Identify the interrupted node. Compare the execution
view with bindings, execution history, and interruption
evidence.

\smallskip
2. Trace relevant predecessor paths in the supplied
dependency graph. Identify the earliest evidence-supported
deviation source. Use the supplied graph as the dependency
reference instead of reconstructing dependencies from
execution order alone.

\smallskip
3. If a prerequisite is missing, introduce a node with
a stable ID and establish its dependency relations before
analyzing downstream impact. Correct dependencies only
when supported by evidence.

\smallskip
\textbf{Forward impact analysis.}

4. Identify the deviation source and all nodes reachable
from it as candidates for reconsideration, including
affected nodes on other branches and previously executed
nodes.

\smallskip
\textbf{Selective plan rectification.}

5. Modify only candidate operations requiring correction.
Update node specifications, output references, and
dependencies consistently.

\smallskip
6. Inspect recorded side effects. Add state-recovery
operations when needed, and place them before operations
requiring the restored state. Editing the plan does not
undo an executed tool action.

\smallskip
7. Preserve unaffected components and still-valid results.
Identify invalidated results even when the corresponding
node specifications remain unchanged.

\smallskip
8. Construct the updated dependency DAG and a compatible
execution view. Specify the starting node, results to
preserve, and nodes requiring re-execution. Re-evaluate
previous skip decisions when their supporting conditions
have changed.

\smallskip
Do not invent facts, tool outputs, or unobserved side effects.

\smallskip
\textbf{Input:}
Task; current dual-view plan; bindings; execution history;
interruption evidence; available tool schemas.

\smallskip
\textbf{Output:}
A JSON object containing:
\texttt{diagnosis} (source, evidence, and affected nodes);
\texttt{rectification} (plan changes and state-recovery nodes);
\texttt{updated\_dual\_view\_plan};
and \texttt{resume} (starting node, preserved results,
and nodes requiring re-execution or re-evaluation).
\end{tcolorbox}

\end{document}